\documentclass[journal]{IEEEtran}
\usepackage{array}
\usepackage{amsmath,amssymb,amsfonts}
\usepackage{textcomp}
\usepackage{url}
\usepackage{verbatim}
\usepackage{graphicx}
\usepackage[caption=false,font=normalsize,labelfont=sf,textfont=sf]{subfig}
\usepackage[nocompress]{cite}
\usepackage{xcolor}
\usepackage{algorithm}
\usepackage{algorithmicx}
\usepackage{algpseudocode}
\usepackage{epstopdf}
\usepackage{bm}
\usepackage{gensymb}
\usepackage{svg}
\usepackage{mathrsfs}
\usepackage{float}
\usepackage{stfloats}
\usepackage{booktabs}
\usepackage{multirow}
\usepackage{graphicx}

\newcommand{\mm}[1]{\mathbf{#1}}

\usepackage{hyperref}
\begin{document}
\bstctlcite{IEEEexample:BSTcontrol}

\title{Deep Bayesian Tracking of UAVs in Uplink User-Cooperative ISAC Systems}

\author{Renjie He,~\IEEEmembership{Graduate Student Member,~IEEE}, Meixia Tao,~\IEEEmembership{Fellow,~IEEE}, \\and Jianhua Mo,~\IEEEmembership{Senior Member,~IEEE}
\thanks{The authors are with the School of Information Science and Electronic Engineering, Shanghai Jiao Tong University, China (e-mails: \{renjiehe\_sjtu, mxtao, mjh\}@sjtu.edu.cn).}
\thanks{Part of this work was presented at IEEE International Conference on Communications (ICC), Glasgow, United Kingdom, May 24, 2026 \cite{previouswork}.}}

\IEEEaftertitletext{\vspace{-1.0\baselineskip}}
\maketitle
\begin{abstract}
We consider maneuvering unmanned aerial vehicle (UAV) tracking in uplink integrated sensing and communication (ISAC) systems, where multiple user equipment (UE) devices cooperatively transmit reference signals for a base station to estimate the target's 3D position and velocity. Residual synchronization offsets and UE positioning errors complicate measurement modeling, while multipath propagation introduces association ambiguity. To address these uncertainties, we develop a deep Bayesian tracker that jointly infers the UAV state and dynamic latent variables characterizing time-varying measurement-error distributions. Introducing these variables as the Gaussian base means of conditional normalizing flows enables flexible non-Gaussian error modeling and analytical latent marginalization. We exploit this property to develop a Rao-Blackwellized particle filter that combines learned UAV dynamics with iterative particle proposal guided by an association-marginalized measurement-set likelihood. The predictive UAV state information and UE-specific latent beliefs are then used by a deep reinforcement learning policy for joint UE selection and subcarrier allocation, closing the ISAC tracking loop. High-fidelity ray-tracing simulations demonstrate superior tracking accuracy and robustness of the proposed scheme over baselines across different UAV maneuvering intensities, UE positioning errors, and UE densities.
\end{abstract}


\section{Introduction}

\IEEEPARstart{D}{riven} by the proliferation of unmanned aerial vehicles (UAVs), the low-altitude economy promises transformative services in logistics, surveillance, and emergency response \cite{jiang2025IntegratedSensing}. At the same time, the widespread availability of consumer UAVs has introduced serious regulatory and security concerns. While existing regulations mandate cooperative status broadcasting, non-cooperative or intrusive UAVs may operate without reporting their state information, thereby posing direct security threats to critical infrastructure and public safety \cite{luo2026AirGuardUAV}. Real-time surveillance and tracking of such targets are therefore indispensable. Dedicated radar networks can provide such capabilities but entail high deployment costs, particularly when seamless coverage is required in urban environments \cite{feng2026CommunicationinfrastructureenabledISAC}. Integrated sensing and communication (ISAC) technology has emerged as a promising alternative. By reusing existing cellular infrastructure and signals for sensing, ISAC provides a scalable and cost-effective foundation for continuously detecting and tracking non-cooperative UAVs.

To overcome the limited sensing capability of a single transceiver, recent studies have pivoted toward networked ISAC architectures \cite{meng2025CooperativeISAC, song2025OverviewCellular, wei2024IntegratedSensing}, in which geographically distributed transceivers, including base stations (BSs) and user equipment (UEs), cooperatively sense targets. Two representative networked ISAC architectures are multi-BS and BS--UE cooperative sensing. In multi-BS cooperative sensing, observations from multiple BSs are fused to exploit spatial diversity. Existing studies have addressed data fusion \cite{wei2024IntegratedSensing}, interference mitigation \cite{liu2026CooperativeSensing}, cross-cell handover \cite{zhao2025NetworkedISACBased}, and resource management \cite{xie2025ModelDrivenSensingNode}. Nevertheless, BS deployment is primarily determined by communication-service requirements and is not reconfigurable, which fundamentally constrains the achievable sensing geometry. This limitation is particularly acute for low-altitude UAV sensing, where sensing geometry has been shown to substantially affect estimation accuracy \cite{gurung20265GISACBased}. 

BS-UE cooperative sensing alleviates this limitation by leveraging the geometric and scheduling flexibility of UEs. In its uplink form, scheduled UEs serve as distributed transmitters and the BS receives the target-reflected signals, forming multiple UE--target--BS bistatic links. The BS extracts measurements such as bistatic range, range rate, and angle from these signals. Since UEs are densely and ubiquitously deployed at street level and can be scheduled on demand, this architecture enables flexible sensing geometry. 
Existing studies on uplink cooperative ISAC have investigated synchronization offset mitigation \cite{ni2021UplinkSensing, chen2024JointLocalization, wang2026TimeVaryingOffset}, target localization \cite{rahman2020FrameworkPerceptive,zhuge2026MultistaticSensing}, and sensing-oriented resource optimization \cite{ni2024FrequencyTimeResource,he2026DesignUplink}.
Despite these advances, closed-loop tracking of maneuvering UAVs and sensing resource allocation remain challenging under realistic measurement errors and ambiguous associations.

Achieving reliable UAV tracking with uplink user-cooperative ISAC in complex urban environments faces three coupled challenges. The first lies in modeling measurement uncertainty arising from multiple error sources. In addition to estimation noise, residual timing offsets (TOs) and carrier-frequency offsets (CFOs) can bias bistatic range and range-rate estimates, while inaccurate UE position information distorts the assumed bistatic geometry. The combined effects of these imperfections can yield UE-specific measurement errors with temporal correlations and potentially non-Gaussian, state-dependent distributions. Existing studies have investigated adaptive filtering under unknown noise statistics using variational Bayesian (VB) inference \cite{huang2018NovelAdaptive,lan2025JointState}, synchronization-offset estimation and mitigation \cite{ni2021UplinkSensing,wang2026TimeVaryingOffset}, and target localization under uncertain transmitter positions \cite{guo2025UserEquipment,zhuge2026MultistaticSensing}. 
Nevertheless, these studies primarily address specific sources of uncertainty and do not explicitly model a measurement likelihood that accounts for their combined effects.

The second challenge arises from measurement-origin uncertainty. In multipath environments, UAV-reflected non-line-of-sight (NLoS) echoes and clutter can generate multiple measurements, making it difficult to identify the UAV's line-of-sight (LoS) return. Various methods have been developed to handle false positives, missed detections, and ambiguous associations, such as probabilistic data association filter (PDAF) \cite{bar-shalom2009ProbabilisticData} and random finite set-based filters \cite{vo2008BayesianFiltering}. However, inaccurate modeling of UE-specific measurement errors can distort association likelihoods and degrade tracking performance. Reliable tracking therefore requires jointly accounting for measurement uncertainty and association ambiguity.

The third challenge lies in allocating limited sensing resources under the discussed uncertainties. In uplink user-cooperative ISAC, UE scheduling selects among available bistatic sensing links, while the resources assigned to these links affect their measurement quality.
Existing studies have employed the Cramér--Rao lower bound (CRLB) to optimize frequency-time resource allocation for parameter estimation \cite{ni2024FrequencyTimeResource}, and the posterior CRLB to optimize sensing-node selection and power allocation for target tracking \cite{xie2025ModelDrivenSensingNode}. 
However, these studies do not explicitly consider the practical imperfections and association ambiguity discussed above. Thus, performance bounds derived under ideal assumptions may not accurately reflect the achievable tracking gains.

In light of these challenges, recent studies have explored deep learning methods for both tracking filter design and resource allocation.
For tracking, expressive neural networks have been integrated into Bayesian filtering to overcome the reliance of model-based methods on restrictive probabilistic assumptions. For example, normalizing Kalman filters augment linear-Gaussian state-space models with normalizing flows to enable tractable inference for non-Gaussian observations \cite{debezenac2020NormalizingKalmana}. In \cite{chen2025NormalizingFlowBased}, differentiable particle filters are proposed to learn flexible transition, measurement, and proposal densities with normalizing flows. Beyond density learning, Learning Flock refines weighted particle sets with neural modules to improve filtering robustness under model mismatch \cite{nuri2025LearningFlock}. However, these studies have not explicitly addressed recursive target-state estimation that jointly accounts for complex UE-specific measurement-error processes and measurement-origin ambiguity.
For resource allocation, deep reinforcement learning (DRL) has been employed for radar dwell-time allocation to improve target tracking accuracy \cite{lu2023ResourceAllocation}. In \cite{fu2026DeepReinforcement}, the authors developed a DRL-based adaptive power allocation scheme to balance communication performance and target tracking accuracy. Nevertheless, measurement-uncertainty-guided resource allocation across multiple cooperative sensing links remains an open challenge in uplink ISAC systems.

To address these issues, we develop a closed-loop framework for maneuvering UAV tracking and sensing resource allocation in uplink user-cooperative ISAC systems. 
To capture realistic measurement errors, we introduce a latent-variable-based measurement model using conditional normalizing flows. The latent variables are recursively inferred alongside the UAV state, allowing the measurement likelihood to adapt to evolving error statistics. 
This joint inference is performed using a learned Rao--Blackwellized particle filter (RBPF) that integrates a learned predictive distribution for UAV dynamics, a measurement-set likelihood accounting for the association uncertainty, and an iterative proposal module for efficient particle sampling.
The predicted particles are then provided to a DRL policy, which jointly selects UEs and allocates subcarriers for the next tracking frame. The main contributions are summarized as follows:

\begin{itemize}
\item We develop a closed-loop framework for maneuvering UAV tracking in uplink user-cooperative ISAC systems under residual synchronization errors, imperfect UE positioning, non-Gaussian estimation noise, and multipath propagation. The framework integrates synchronization compensation, static clutter suppression, two-stage Newtonized orthogonal matching pursuit (NOMP)-based measurement extraction, deep Bayesian tracking, and DRL-based cooperative UE selection and subcarrier allocation.

\item We propose a deep Bayesian filter based on RBPF to jointly infer UAV states and the latent features of time-varying measurement errors. These errors are modeled using conditional normalizing flows, with the latent variables inserted at the mean of their base distributions. This allows for both flexible representation of the measurement error distributions and analytical marginalization of the latent variables required by the RBPF framework. The filter further incorporates a learned flow-based predictive model to learn UAV maneuvers and a likelihood-informed iterative particle proposal to improve posterior inference.

\item We develop a belief-conditioned DRL policy that jointly determines the number and identities of scheduled UEs and their subcarrier allocations. By incorporating predicted UAV-state uncertainty and UE-specific measurement-error beliefs, the policy adapts sensing resources to improve tracking accuracy.

\item We develop a high-fidelity simulation platform incorporating a diverse dataset of maneuvering UAV trajectories and ray-traced propagation channels. Extensive numerical evaluations demonstrate the proposed framework's tracking accuracy and robustness across different UAV maneuver modes, UE positioning errors, and UE densities. Comparisons with baselines and ablation studies further validate the effectiveness of the proposed approach.
\end{itemize}

Compared with the preliminary conference version \cite{previouswork}, this paper incorporates synchronization errors, non-Gaussian measurement errors, multipath propagation, and association ambiguity. It further develops a learned RBPF and replaces heuristic resource allocation with a DRL-based policy.

The remainder of this paper is organized as follows. Section II establishes the ISAC system model. Section III details the measurement extraction pipeline. Section IV formulates the deep Bayesian filtering framework. Section V presents the sensing resource allocation algorithm. Section VI introduces the simulation platform and datasets. Section VII presents numerical evaluations, and Section VIII concludes the paper.

\textit{Notations:} $[\cdot]^{T}$, $[\cdot]^*$, and $[\cdot]^{H}$ denote the transpose, conjugate, and Hermitian transpose of a matrix, respectively;
$\otimes$, $\odot$ and $\oslash$ denote the Kronecker product, the element-wise product and division, respectively;
$\mm 1_{n}$ denotes an $n \times 1$ all-ones vector; 
$[\cdot]_{i,j}$ denotes the matrix element at the $i$-th row and $j$-th column;
$\operatorname{vech}(\cdot)$ denotes the half-vectorization operator;
$\jmath=\sqrt{-1}$ is the imaginary unit;
$\mathcal N(\boldsymbol\mu,\boldsymbol\Sigma)$ denotes the Gaussian distribution with mean $\boldsymbol\mu$ and covariance
$\boldsymbol\Sigma$; $\mathcal N(\mathbf z;\boldsymbol\mu,\boldsymbol\Sigma)$ denotes
its probability density function (pdf) evaluated at $\mathbf z$.

\section{System Model and Overall Tracking Framework}
\label{sec:system_framework}

\begin{figure}
    \centering
    \setlength{\abovecaptionskip}{-1pt}
    \includegraphics[width=0.41\textwidth]{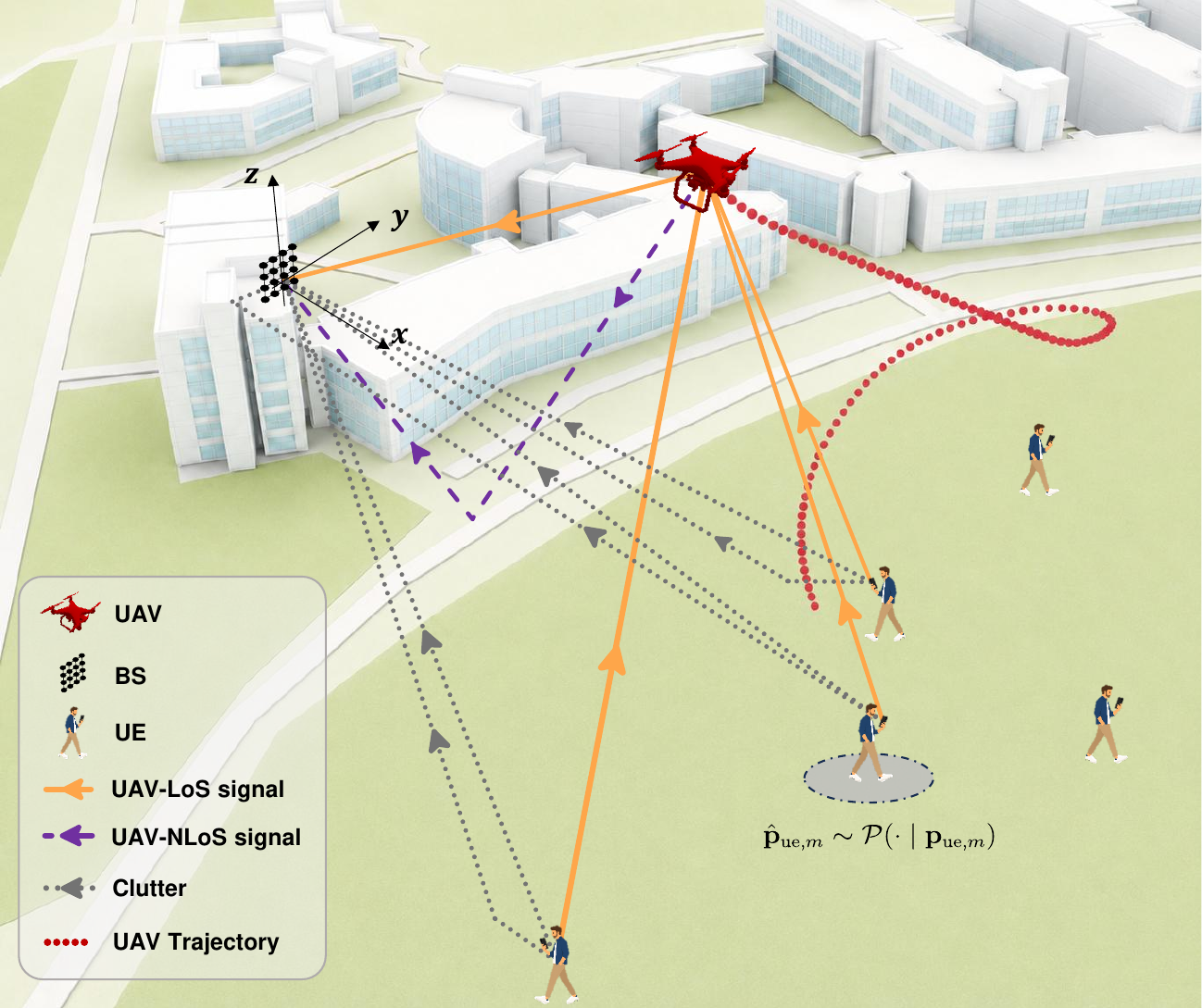}
    \caption{Aerial view of the multi-user uplink ISAC scenario in a real-world campus environment.}
    \label{fig:1}
    \vspace{-8pt}
\end{figure}

\subsection{Signal Model}
\label{subsec:signal_model}
We consider a multi-user uplink ISAC scenario as shown in Fig.~\ref{fig:1}, where a BS tracks a maneuvering UAV by exploiting sensing reference signals transmitted by multiple UEs. The BS is located at the origin of a Cartesian coordinate system and is equipped with a uniform planar array (UPA) with $N_R=N_R^y\times N_R^z$ antenna elements. There are in total $M$ single-antenna UEs, indexed by $m\in\mathcal{M}\triangleq\{1,\ldots,M\}$, and they are located at quasi-static positions on the ground. 
The UAV is the sensing target, and the propagation from each UE to the BS includes direct UE--BS paths, a LoS UE--UAV--BS path and UAV-reflected NLoS paths.
The ISAC tracking process consists of $L$ sensing frames, indexed by $l\in\mathcal{L}\triangleq\{1,\ldots,L\}$. Each frame contains $N_s$ consecutive OFDM symbols, each with $K$ subcarriers indexed by $k\in\mathcal K\triangleq\{0,\ldots,K-1\}$. In each frame $l$, the BS schedules a subset of UEs, denoted by $\mathcal M_l\subseteq\mathcal M$, and assigns the $K$ subcarriers to the scheduled users for uplink transmission. We adopt a non-overlapping contiguous subcarrier block assignment strategy. 
Let $\mathcal K_{m,l}\subseteq\mathcal K$ denote the contiguous subcarrier block assigned to UE $m\in \mathcal M_l$, which is used over all $N_s$ symbols in the frame. 

Let $\mm Y_l\in\mathbb C^{N_R\times N_s\times K}$ denote the baseband received frequency-domain signal at the BS in frame $l$. For symbol $n$ and subcarrier $k$, the received signal on $N_R$ antennas is
\begin{equation}
\mm Y_l[:,n,k]
=
\sum_{m\in\mathcal M_l}
\epsilon_{m,l,k}
\mm h^{\mathrm{eff}}_{m,l,n,k} X_l[n,k]
+
\mm N_l[:,n,k],
\label{eq:received_tensor}
\end{equation}
where $X_l[n,k]$ is the uplink sensing reference symbol transmitted by the associated UE on resource element $(n,k)$, $\epsilon_{m,l,k}=1$ if $k\in\mathcal K_{m,l}$ and $\epsilon_{m,l,k}=0$ otherwise, $\mm N_l[:,n,k]\sim\mathcal{CN}(\mm 0,\sigma^2\mm I_{N_R})$ is the additive noise, and $\mm h^{\mathrm{eff}}_{m,l,n,k}\in\mathbb C^{N_R}$ is the effective channel of UE $m$ by taking into account uplink synchronization offsets as elaborated below.

We first define the physical propagation channel $\mm h_{m,l,n,k}$ from UE $m$ to the BS on subcarrier $k$ of OFDM symbol $n$ in frame $l$. It consists of one UAV LoS path, $P_{m,l}$ resolvable UAV-reflected NLoS paths, and $Q_{m,l}$ resolvable static environmental paths, which are also known as clutter:
\begin{equation}
    \mm h_{m,l,n,k}
    =
    \mm h_{m,l,n,k}^{\mathrm{LoS}}
    +
    \mm h_{m,l,n,k}^{\mathrm{NLoS}}
    +
    \mm h_{m,l,n,k}^{\mathrm{clutter}},
    \label{eq:h}
\end{equation}
where
\begin{align}
\mm h_{m,l,n,k}^{\mathrm{LoS}}
&=
\mu_{m,l}
\mm g_{n,k}
(v_{m,l},r_{m,l},\psi_l,\varphi_l),
\label{eq:los_channel}\\
\mm h_{m,l,n,k}^{\mathrm{NLoS}}
&=
\sum_{p=1}^{P_{m,l}}
\bar\mu_{m,l,p}
\mm g_{n,k}
(\bar v_{m,l,p},\bar r_{m,l,p},
\bar\psi_{m,l,p},\bar\varphi_{m,l,p}),
\label{eq:nlos_channel}\\
\mm h_{m,l,n,k}^{\mathrm{clutter}}
&=
\sum_{q=1}^{Q_{m,l}}
\tilde\mu_{m,l,q}
\mm g_{n,k}
(0,\tilde r_{m,l,q},
\tilde\psi_{m,l,q},\tilde\varphi_{m,l,q}).
\label{eq:clutter_channel}
\end{align}
Here, $\mm g_{n,k}(v,r,\psi,\varphi)
\triangleq
e^{\jmath 2\pi\left(nvT_s/\lambda-k r\Delta f/c\right)}
\mm a(\psi,\varphi)$ denotes the Doppler--delay--spatial response vector, $r$ and $v$ are the range and range rate of the propagation path, $\Delta f$ is the subcarrier spacing, $T_s$ is the OFDM symbol duration, $\lambda$ is the carrier wavelength, $c$ is the speed of light, $\mm a(\psi, \varphi) \in \mathbb{C}^{N_R}$ is the receive array response defined with direction cosines $\psi=\sin\phi\cos\theta$ and $\varphi=\sin\theta$, where $\phi$ is the azimuth angle and $\theta$ is the elevation angle. The channel coefficient, bistatic range, and bistatic range rate of the UAV-reflected LoS path are denoted by $\mu_{m,l}$, $r_{m,l}$, and $v_{m,l}$, respectively, where
\begin{align}
    \mu_{m,l}
    &=\sqrt{\frac{\lambda^2 \sigma_{\text{RCS},m,l}}
    {(4\pi)^3\|\mm p_l-\mm p_{\mathrm{ue},m}\|^2\|\mm p_l\|^2}}e^{\jmath\alpha_{m,l}},
    \label{eq:mu}\\
    r_{m,l}
    &=\|\mm p_l\|+\|\mm p_l-\mm p_{\mathrm{ue},m}\|,
    \label{eq:r}\\
    v_{m,l}
    &=\left(
    \frac{\mm p_l}{\|\mm p_l\|}
    +
    \frac{\mm p_l-\mm p_{\mathrm{ue},m}}
    {\|\mm p_l-\mm p_{\mathrm{ue},m}\|}
    \right)^T\mm v_l.
    \label{eq:v}
\end{align}
Here, $\alpha_{m,l}$ denotes the propagation phase, $\mm p_{\mathrm{ue},m}$ denotes the position of UE $m$ which is assumed quasi-static over sensing frames, $\mm p_l$ and $\mm v_l$ denote the UAV position and velocity, respectively. The maneuvering UAV trajectory $\{(\mm p_l,\mm v_l)\}_{l\in\mathcal L}$ is generated by a discrete-time Markov jump motion model, as detailed in Section~\ref{subsec:trajectory_generation}. The bistatic radar cross section (RCS) of the UAV is denoted as $\sigma_{\text{RCS},m,l}$, which is modeled as a deterministic function of the incident direction from UE $m$ and the observation direction toward the BS. This mapping is implemented as a look-up table obtained from electromagnetic simulations, as detailed in Section~\ref{sec:RCS}. The parameters of the $p$-th UAV-reflected NLoS path and the $q$-th environmental path are defined analogously to \eqref{eq:mu}--\eqref{eq:v} and are omitted for brevity.

In this paper, we consider a practical uplink system with remaining synchronization errors after coarse synchronization. We assume that the cyclic prefix accommodates both the multipath delay spread and timing misalignment, rendering inter-symbol interference negligible, while the CFOs are sufficiently small to neglect inter-carrier interference and inter-UE leakage. Let $\tau_{m,l}^{\text{TO}}$ and $\nu_{m,l}^{\text{CFO}}$ denote the TO and CFO of UE $m$ at frame $l$, respectively. Both offsets are assumed constant within one frame but evolve slowly across frames \cite{wang2026TimeVaryingOffset}. Under these assumptions, the effective channel in \eqref{eq:received_tensor} can be expressed as

\begin{equation}
    \mm h^{\mathrm{eff}}_{m,l,n,k}
    =
    e^{\jmath 2\pi\left(nT_s\nu_{m,l}^{\text{CFO}}-k\Delta f\tau_{m,l}^{\text{TO}}\right)}
    \mm h_{m,l,n,k}.
    \label{eq:effective_channel}
\end{equation}

\subsection{Overall Tracking Framework}
\label{sec:overall_framework}
\begin{figure}
    \centering
    \setlength{\abovecaptionskip}{-1pt}
    \includegraphics[width=0.35\textwidth]{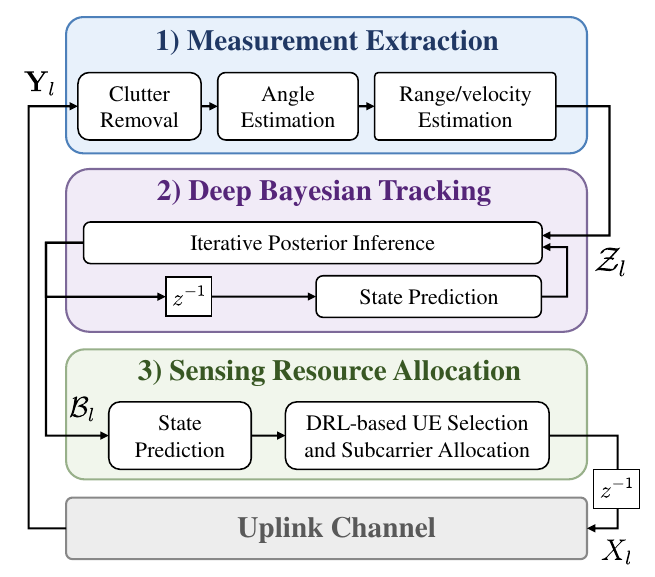}
    \caption{Overall tracking framework illustration.}
    \label{fig:framework}
    \vspace{-6pt}
\end{figure}

As illustrated in Fig.~\ref{fig:framework}, the proposed closed-loop uplink ISAC tracking framework comprises three modules: measurement extraction, deep Bayesian tracking, and sensing resource allocation. In each frame, Module~1 extracts measurements from the received signal, based on which Module~2 updates the posterior distribution. Module~3 then uses the updated posterior to determine the resource allocation for the next frame, thereby closing the tracking loop.

\subsubsection{Module 1 (Measurement extraction)}
This module extracts the measurement set $\mathcal Z_l$ from the received signal $\mm Y_l$. After suppressing static clutter, receive directions are first estimated by jointly processing the signals from all scheduled UEs. For each candidate direction, UE-specific bistatic range/range-rate candidates are then extracted from the corresponding beamformed signals. These measurement candidates collectively form $\mathcal Z_l$. The extraction procedure is detailed in Section~\ref{sec:III}.

\subsubsection{Module 2 (Deep Bayesian Tracking)}
This module takes the measurement set $\mathcal Z_l$
from Module 1 and the state distribution from the
previous frame as inputs to estimate the position and velocity of the UAV.
It employs a deep Bayesian filtering framework that
accounts for imperfect UE position information,
TOs, CFOs, and non-Gaussian measurement errors.
The tracking formulation and algorithms are detailed
in Section~\ref{sec:IV}.

\subsubsection{Module 3 (UE selection and subcarrier allocation)}
Based on the tracking posterior $\mathcal B_l$ provided by Module~2, this 
module employs a DRL policy to determine the cooperative UE selection and subcarrier allocation for the next frame, with the objective of improving the predicted tracking performance. The detailed resource allocation design is presented in Section~\ref{sec:V}.

\section{Kinematic Parameter Estimation}
\label{sec:III}
This section detects candidate propagation components from the received signal $\mm Y_l$ and estimates their direction, range, and range-rate parameters. Since the transmitted sensing symbols are known at the BS, we obtain the symbol-compensated observation tensor as
$\hat{\mm Y}_l[:,n,k]=\mm Y_l[:,n,k]X_l^*[n,k]/|X_l[n,k]|$.
To avoid the high computational complexity of joint processing in the space--time--frequency domain, we employ a two-stage NOMP estimator \cite{mamandipoor2016NewtonizedOrthogonal} detailed in Section \ref{sec:III-B}. Static clutter is suppressed beforehand, as described next.

\subsection{Static Clutter Removal} \label{sec:clutter removal}
Static clutter refers to undesired reflections from stationary environmental objects, such as buildings and the ground. 
These components can be substantially stronger than the UAV-reflected signals and are therefore suppressed prior to measurement extraction.
Although the static paths have zero motion-induced Doppler, the CFO of UE $m$ introduces a common frequency shift $\nu_{m,l}^{\mathrm{CFO}}$ to all paths, making direct zero-Doppler suppression ineffective.\footnote{With non-negligible UE mobility, stationary clutter may also exhibit physical Doppler due to UE motion. Compensating for this motion is left for future work, while the subsequent processing framework remains applicable.} 
We therefore estimate and compensate the synchronization offsets of each scheduled UE before clutter removal.

There are various methods for UE synchronization offsets estimation \cite{ni2021UplinkSensing, wang2026TimeVaryingOffset}. As the proposed modules do not rely on a particular method, we present a simple OMP estimator as an example. Assume the BS--UE LoS path is available. 
For UE $m$, let $\hat{\tau}_{m,l}^{\text{UE}}$ and $\hat{\nu}_{m,l}^{\text{UE}}$ respectively denote the delay and Doppler estimates of the path selected in the first OMP iteration.
Given imperfect position information $\hat{\mm p}_{\mathrm{ue},m}$ (e.g. a GNSS position reported by the UE $m$), its TO and CFO are estimated as $\hat{\tau}_{m,l}^{\text{TO}} = \hat{\tau}_{m,l}^{\text{UE}} - \|\hat{\mm p}_{\mathrm{ue},m}\|/c$ and $\hat{\nu}_{m,l}^{\text{CFO}} = \hat{\nu}_{m,l}^{\text{UE}}$, respectively. The estimated offsets are then compensated in the observation tensor of each UE. After processing for all scheduled UEs, the resulting aggregate observation tensor is denoted by $\tilde{\mm Y}_l\in\mathbb C^{N_R\times N_s\times K}$. Residual TO and CFO errors in $\tilde{\mm Y}_l$ are accounted for in Section~\ref{sec:IV}.

After compensation, the static components are concentrated around zero Doppler and can be suppressed by mean-removal along the OFDM-symbol dimension. Specifically, let $\hat{\mm H}_{l}[n_r,:,:]\in\mathbb C^{(N_s-1)\times K}$ denote the filtered time--frequency observation at the $n_r$-th BS antenna. It can be obtained as
\begin{equation}
    \hat{\mm H}_{l}[n_r,:,:]
    =
    \mm U \mm P\tilde{\mm Y}_{l}[n_r,:,:],
    \quad n_r=1,\ldots,N_R,
    \label{eq:removal}
\end{equation}
where $\mm P=\mm I_{N_s}-\frac{1}{N_s}\mm 1_{N_s}\mm 1_{N_s}^{\mathrm T}$ is the orthogonal projector that removes the mean over the $N_s$ OFDM symbols, $\mm U\in\mathbb C^{(N_s-1)\times N_s}$ is a whitening matrix which satisfies $\mm U\mm U^T=\mm I_{N_s-1}$ and $\mm U \mm 1_{N_s} = \mm 0$.

\subsection{Two-stage NOMP-based measurement extraction} \label{sec:III-B}
In Stage I, receive directions are estimated by exploiting the signals from all scheduled UEs. Under each obtained direction, Stage II estimates the UE-specific bistatic range and range-rate. The resulting estimates form the measurement set for subsequent target tracking.

\subsubsection{Stage I: Receive Direction Estimation}
The processed space--time--frequency observation tensor $\hat{\mm H}_{l}$ is reshaped as a matrix $\bar{\mm H}_{l}\in\mathbb C^{N_R\times (N_s-1)K}$, where each column is treated as an effective snapshot for direction estimation. Adopting a two-dimensional multiple-measurement-vector model \cite{zhu2019MultisnapshotNewtonized}, $\bar{\mm H}_{l}$ can be expressed as
\begin{equation}
    \bar{\mm H}_{l}
    =
    \sum_{i=1}^{K_{l}}
    \mathbf d(\boldsymbol\vartheta_{l,i})
    \mathbf c_{l,i}^{T}
    + \bar{\mathbf N}_{l},
    \label{eq:angle_mmv_model}
\end{equation}
where $\mathbf c_{l,i}\in\mathbb C^{(N_s-1)K}$ collects the complex
coefficients,
$\mathbf d(\boldsymbol\vartheta)=\frac{1}{\sqrt{N_R}}\mathbf a(\psi,\varphi)$
is the unit-norm spatial steering vector,
$K_l$ denotes the number of distinct receive directions, and
$\boldsymbol\vartheta_{l,i}=[\psi_{l,i},\varphi_{l,i}]^T$
denotes the receive direction vector.

The NOMP algorithm detects directions iteratively. Let $\mm E_{l}^{(t-1)}$ denote the residual channel matrix obtained by projecting $\bar{\mm H}_{l}$ onto the orthogonal complement of the subspace spanned by the steering vectors of the already-estimated directions. A new direction is declared only if the maximum residual correlation energy over the direction grid $\mathcal G_{\vartheta}$ exceeds a predefined threshold $\gamma$, i.e.
\begin{equation}
    \max_{\bm\vartheta\in\mathcal G_{\vartheta}}
    \left\|
    \mathbf d^H(\boldsymbol\vartheta)
    \mm E_{l}^{(t-1)}
    \right\|_2^2
    >
    \gamma.
    \label{eq:angle_detection_condition}
\end{equation}
The detected direction is initialized by the grid maximizer in \eqref{eq:angle_detection_condition} and is then refined off-grid by a two-dimensional Newton update, followed by cyclic refinement of all detected directions \cite{mamandipoor2016NewtonizedOrthogonal}. The iteration terminates when \eqref{eq:angle_detection_condition} fails, yielding the direction estimate set $\widehat\Omega_l=\{\hat{\boldsymbol\vartheta}_{l,t}\}_{t=1}^{\widehat K_l}$, where $\widehat K_l$ denotes the number of detected directions in frame $l$.

\subsubsection{Stage II: Bistatic Range and Range-Rate Estimation}
For each direction $\hat{\boldsymbol\vartheta}_{l,t}$ from Stage I,
we apply the receive beamformer
$\mm w_{l,t}=\mathbf d(\hat{\boldsymbol\vartheta}_{l,t})$ to $\hat{\mm H}_{l}$ contributed by UE $m$ on its subcarrier block $\mathcal K_{m,l}$.
The resulting beamformed observation for UE $m$ is
$\bar{\mm H}_{m,l,t}\in\mathbb C^{(N_s-1)\times K_{m,l}}$, where $K_{m,l}\triangleq|\mathcal K_{m,l}|$.

We employ a two-dimensional single-measurement-vector model for joint range and range-rate estimation:
\begin{equation}
\begin{aligned}
    \operatorname{vec}(\bar{\mm H}_{m,l,t})
    =\sum_{j=1}^{J_{m,l}}
    c_{m,l,t,j}\mm d_{m,l}(\bm\eta_{m,l,j})
    +\mm n_{m,l,t},
\end{aligned}
    \label{eq:rv_model}
\end{equation}
where $J_{m,l}$ is the number of path components in UE $m$'s processed
channel, $c_{m,l,t,j}$ is the complex coefficient after combining, $\mm n_{m,l,t}$ is the processed noise, $\bm\eta_{m,l,j}=[r_{m,l,j},v_{m,l,j}]^T$ contains the bistatic range and range rate of path $j$, and $\mm d_{m,l}(\bm\eta)=\mm d_{m,l}^{\mathrm R}(r)\otimes\mm d^{\mathrm V}(v)$ is the joint steering vector with
\begin{align}
    \mm d_{m,l}^{\mathrm R}(r)
    &=\frac{1}{\sqrt{K_{m,l}}}
    \left[e^{-\jmath 2\pi k\Delta f r/c}\right]_{k\in\mathcal K_{m,l}},
    \label{eq:range_atom}\\
    \mm d^{\mathrm V}(v)
    &=\frac{1}{\sqrt{N_s}}\mm U\mm P
    \left[e^{\jmath 2\pi(n-1)T_s v/\lambda}\right]_{n=1}^{N_s}.
    \label{eq:processed_velocity_atom}
\end{align}

The same NOMP procedure as in Stage I is applied to \eqref{eq:rv_model} over the joint range and range-rate grid $\mathcal G_{\eta} = \mathcal G_{\mathrm R}\times\mathcal G_{\mathrm V}$, with detection threshold $\gamma_{\eta}$. More specifically, each iteration forms the residual by projecting $\operatorname{vec}(\bar{\mm H}_{m,l,t})$ onto the orthogonal complement of the current joint steering matrix, accepts the grid maximizer if the maximum residual correlation energy exceeds $\gamma_{\eta}$, and refines all accepted candidates by two-dimensional Newton updates followed by cyclic refinement \cite{mamandipoor2016NewtonizedOrthogonal}. This yields $\widehat\Gamma_{m,l,t}=\big\{\hat{\boldsymbol\eta}_{m,l,t,j}\big\}_{j=1}^{\widehat J_{m,l,t}}$ for each scheduled UE,  where $\widehat J_{m,l,t}$ is the number of components detected
for UE $m$ under receive direction $t$. Collecting the estimates from all UEs, we have a set $\widehat{\boldsymbol\Gamma}_{l,t}=\{\widehat\Gamma_{m,l,t}\}_{m\in\mathcal M_l}$.

Finally, the estimated directions and their associated UE-specific
range/range-rate candidates form the measurement set
\begin{equation}
\begin{aligned}
    \mathcal Z_l=\Big\{&\Big(
    \hat{\boldsymbol\vartheta}_{l,t},
    \widehat{\boldsymbol\Gamma}_{l,t}
    \Big):
    t=1, \dots, \widehat K_l\Big\},
\end{aligned}
\label{eq:nomp_measurement_union}
\end{equation}
with $\mathcal Z_l=\varnothing$ if no direction is detected.

\providecommand{\secivtodo}[2]{%
    \par\begingroup\color{blue}\noindent
    \textbf{[Author input #1:]} #2\par\endgroup}

\vspace{-6pt}

\section{UAV Tracking with Deep Bayesian Filtering}
\label{sec:IV}

\begin{figure*}[t]
    \centering
    \setlength{\abovecaptionskip}{-10pt}
    \includegraphics[width=0.96\textwidth]{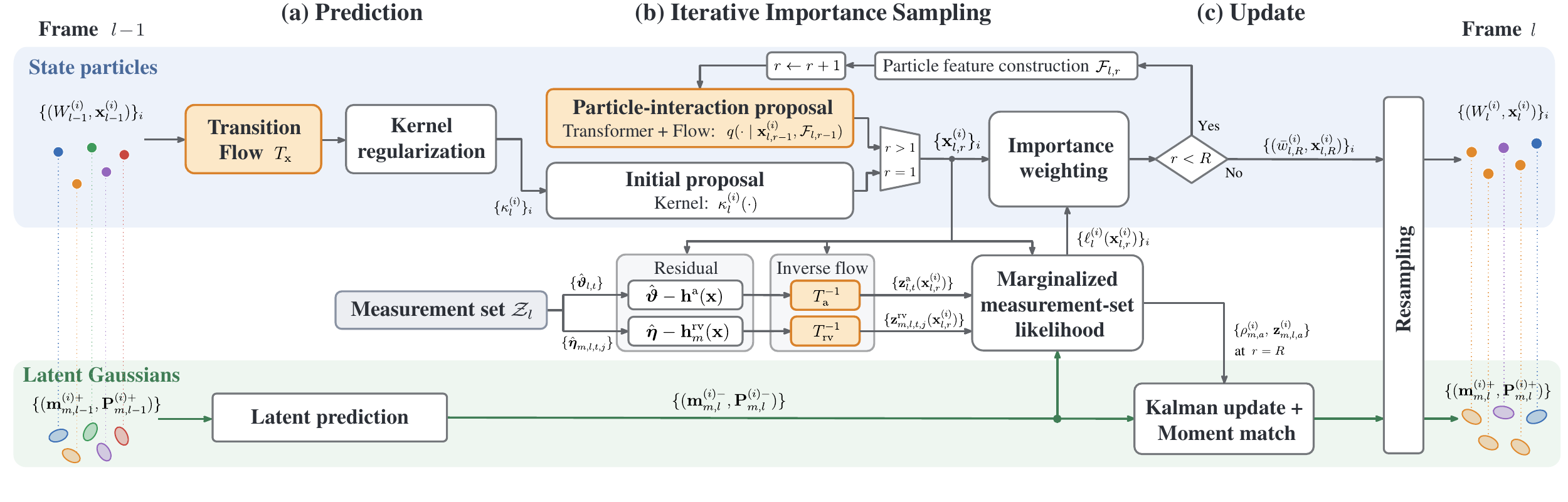}
    \caption{Architecture of the proposed tracker. Each UAV-state particle carries block-factorized Gaussian latent beliefs. (a) Flow-based state prediction, kernel regularization, and Gaussian latent prediction. (b) Initial proposal and iterative particle-interaction proposals, with importance weighting based on the marginalized measurement-set likelihood. (c) Kalman updates and moment matching of the latent variables, followed by joint resampling.}
    \label{fig:tracker}
    \vspace{-8pt}
\end{figure*}

This section develops a deep Bayesian tracker that jointly infers the UAV state and dynamic latent variables that characterize the measurement-error distribution. It combines learned probabilistic models with RBPF \cite{murphy2001rao}, as illustrated in Fig.~\ref{fig:tracker}.

\vspace{-6pt}

\subsection{Bayesian Tracking Formulation}
\label{sec:seciv_formulation}

Let $\mm x_l=[\mm p_l^T,\mm v_l^T]^T\in\mathbb R^6$ denote the UAV kinematic state at frame $l$. We track $\mm x_l$ using the measurement set $\mathcal Z_l$ extracted by the two-stage NOMP estimator. 
In addition to instantaneous estimation noise, measurement errors arise from residual TO and CFO
after the compensation in Section~\ref{sec:clutter removal} and from inaccuracies in the reported UE positions. The overall measurement-error distribution is generally unknown, non-Gaussian, and time-varying. To account for this, we develop a learnable measurement model conditioned on dynamic latent variables, which are inferred jointly with the UAV kinematic state to enable the measurement likelihood to adapt over time. The two-stage estimator structure motivates two types of latent variables. Because the receive direction is estimated jointly from the signals of all scheduled UEs, we introduce a global latent vector $\boldsymbol\omega_{0,l}\in\mathbb R^2$ to characterize the angular errors. In contrast, the residual offsets and UE-position errors differ across UEs, so a UE-specific latent vector $\boldsymbol\omega_{m,l}\in\mathbb R^2$ models the range and range-rate errors of each UE $m\in\mathcal M$. Let $\boldsymbol\omega_l=
[\boldsymbol\omega_{0,l}^T,\ldots,\boldsymbol\omega_{M,l}^T]^T$ collect all latent variables. The augmented tracking state is then defined as $\boldsymbol\chi_l=[\mm x_l^T,\boldsymbol\omega_l^T]^T$.

Given $\mathcal Z_{1:l}$, the objective is to recursively infer $p(\boldsymbol\chi_l|\mathcal Z_{1:l})$. Under first-order Markov dynamics and measurements conditionally independent of the past given the current state, the Bayesian prediction and update are given by \cite{bar-shalom2011TrackingData}
\begin{align}
    p(\boldsymbol\chi_l|\mathcal Z_{1:l-1})
    &=\int p(\boldsymbol\chi_l|\boldsymbol\chi_{l-1})
    p(\boldsymbol\chi_{l-1}|\mathcal Z_{1:l-1})\,
    \mathrm d\boldsymbol\chi_{l-1},
    \label{eq:seciv_dynamic_static_prediction}\\
    p(\boldsymbol\chi_{l}|\mathcal Z_{1:l})
    &= \frac{p(\mathcal Z_l|\boldsymbol\chi_l)p(\boldsymbol\chi_l|\mathcal Z_{1:l-1})}
    {\int p(\mathcal Z_l|\boldsymbol\chi_l)p(\boldsymbol\chi_l|\mathcal Z_{1:l-1})\mathrm d\boldsymbol\chi_{l}},
    \label{eq:seciv_dynamic_static_update}
\end{align}
where $p(\boldsymbol{\chi}_l|\boldsymbol\chi_{l-1})$ is the transition density, and $p(\mathcal Z_l|\boldsymbol{\chi}_l)$ is the measurement likelihood. This recursion admits no closed-form solution owing to the nonlinear bistatic geometry and non-Gaussian measurement errors.

\subsection{Rao--Blackwellized Filtering Architecture}
\label{sec:seciv_rb}

Particle filters (PFs) are widely used to approximate intractable posteriors with weighted particles \cite{bar-shalom2011TrackingData}. At each frame, particles are sampled from a proposal distribution and assigned importance weights. However, directly applying a PF to the augmented state $\boldsymbol\chi_l$ requires sampling in a space with $6+2(M+1)$ dimensions, which increases with the number of UEs. 
This exacerbates the particle-weight degeneracy problem, reducing the efficiency of importance sampling.

To reduce the sampling dimension, we employ the idea of RBPF \cite{murphy2001rao}: sampling only a subset of the filtering state while marginalizing the remaining variables. Specifically, the UAV kinematic state $\mm x_l$ is represented by particles to capture its non-Gaussian posterior, while the latent variables are analytically marginalized. 
To enable this marginalization, we adopt conditionally linear Gaussian (CLG) latent dynamics
and design a learnable measurement likelihood
such that the latents admit Gaussian updates conditioned on each UAV state particle and measurement-association hypothesis.

The posterior at frame $l-1$ is approximated by weighted kinematic particles, each paired with a Gaussian belief factorized across the latent variables:
\begin{align}
    &p(\boldsymbol\chi_{l-1}|\mathcal Z_{1:l-1})
    \approx \sum_{i=1}^{N_p}W_{l-1}^{(i)}
    \biggl[
    \delta(\mm x_{l-1}-\mm x_{l-1}^{(i)})
    \notag\\
    &\qquad \qquad\times\prod_{m=0}^{M}
    \mathcal N\!\left(
    \boldsymbol\omega_{m,l-1};
    \mm m_{m,l-1}^{(i)+},
    \mm P_{m,l-1}^{(i)+}
    \right)\biggr],
    \label{eq:seciv_belief}
\end{align}
where $\delta(\cdot)$ denotes the Dirac delta function,
$N_p$ is the number of particles, and $W_{l-1}^{(i)}$
is the normalized weight of particle $i$, satisfying
$\smash{\sum_i W_{l-1}^{(i)}=1}$. Throughout this section, the superscripts $-$ and $+$ denote predictive and posterior quantities, respectively. For each particle $i$, $\smash{\mm m_{m,l-1}^{(i)+}}$ and $\smash{\mm P_{m,l-1}^{(i)+}}$ denote the posterior mean and covariance of $\boldsymbol\omega_{m,l-1}$, respectively.

Each frame consists of three operations. First, the UAV particles and latent Gaussian beliefs are predicted using their respective learned transition models, as shown in Fig.~\ref{fig:tracker}(a).
Then, the likelihood marginalized over the latents and measurement associations guides an iterative
proposal to generate the posterior UAV kinematic particles, as shown in Fig.~\ref{fig:tracker}(b).
Finally, the latent beliefs are updated by Kalman equations and association-weighted moment matching, and the particles are resampled according to their weights, as shown in Fig.~\ref{fig:tracker}(c). 
We next elaborate on each step.

\subsection{Prediction Models}
\label{sec:seciv_models}
\label{sec:seciv_prediction}

\subsubsection{Kinematic and Latent Prediction}
To capture UAV maneuvers, we model deviations from
constant-velocity motion using a conditional normalizing
flow \cite{papamakarios2021Normalizing}, 
\begin{equation}
    \mm x_l= \begin{bmatrix}
    \mm I_3&\Delta t\,\mm I_3\\
    \mm 0_3&\mm I_3
    \end{bmatrix}\mm x_{l-1}
    +T_{\mathrm x}(\boldsymbol\xi^x_l;\mm x_{l-1}),
    \label{eq:seciv_motion}
\end{equation}
where $\Delta t$ is the frame interval, $T_{\mathrm x}(\cdot;\mm x_{l-1})$ is an invertible conditional flow transformation that converts Gaussian noise $\boldsymbol\xi^x_l\sim\mathcal N(\mm0,\mm I_6)$ to a state-dependent and non-Gaussian distribution. Propagating each particle $\mm x_{l-1}^{(i)}$ independently according to \eqref{eq:seciv_motion} yields the predicted particle $\widetilde{\mm x}_l^{(i)}$ with weight $W_{l-1}^{(i)}$.

The latent variables evolve according to learned linear Gaussian dynamics, with process noise assumed independent across latent blocks and frames. Let $\boldsymbol\Phi_m,\mm Q_m\in\mathbb R^{2\times2}$ denote the learnable transition matrix and process-noise covariance, respectively.
We set $(\boldsymbol\Phi_0,\mm Q_0)=(\boldsymbol\Phi_{\mathrm a},\mm Q_{\mathrm a})$
for the global latent and $(\boldsymbol\Phi_m,\mm Q_m)=(\boldsymbol\Phi_{\mathrm{rv}},\mm Q_{\mathrm{rv}})$ for all $m\in\mathcal M$. The Gaussian prediction for particle $i$ is given by
\begin{align}
    \mm m_{m,l}^{(i)-}
    &=\boldsymbol\Phi_m\mm m_{m,l-1}^{(i)+},
    \label{eq:seciv_latent_prediction_mean}\\
    \mm P_{m,l}^{(i)-}
    &=\boldsymbol\Phi_m\mm P_{m,l-1}^{(i)+}
      \boldsymbol\Phi_m^T+\mm Q_m.
    \label{eq:seciv_latent_prediction_cov}
\end{align}

The resulting predictive latent density is denoted by
$G_l^{(i)-}(\boldsymbol\omega_l)=\prod_{m=0}^{M}\mathcal N(\boldsymbol\omega_{m,l};\mm m_{m,l}^{(i)-},\mm P_{m,l}^{(i)-})$.

\subsubsection{Regularized Predictive Distribution}
To mitigate sample impoverishment, i.e., the
loss of particle diversity caused by resampling \cite{musso2001Improving}, we apply a regularization technique \cite{silverman1986Density} to the predicted particles using a Gaussian kernel,
\begin{equation}
    \kappa_l^{(i)}(\mm x)
    =\mathcal N\!\left(
    \mm x;
    a_l\widetilde{\mm x}_l^{(i)}
    +(1-a_l)\bar{\mm x}_l,
    h_l^2\mm\Sigma_l
    \right),
    \label{eq:seciv_kernel}
\end{equation}
where $\bar{\mm x}_l=\smash{\sum_{i}W_{l-1}^{(i)}\widetilde{\mm x}_l^{(i)}}$ is the weighted mean, and $\mm\Sigma_l=\smash{\sum_{i}W_{l-1}^{(i)}(\widetilde{\mm x}_l^{(i)}-\bar{\mm x}_l)(\widetilde{\mm x}_l^{(i)}-\bar{\mm x}_l)^T}$ is the weighted covariance.
Following \cite{silverman1986Density},
we set $h_l=\rho(2N_p)^{-1/10}$ and
$a_l=\sqrt{1-h_l^2}$, where $\rho>0$ is a learnable parameter.
The resulting regularized predictive distribution is
\begin{equation}
    \widetilde p(\boldsymbol\chi_{l}|\mathcal Z_{1:l-1})
    =\sum_{i=1}^{N_p}W_{l-1}^{(i)}
    \kappa_l^{(i)}(\mm x_l)
    G_l^{(i)-}(\boldsymbol\omega_l).
    \label{eq:seciv_regularized_prediction}
\end{equation}

\subsection{Measurement Likelihood Model}
\label{sec:seciv_measurement}

\subsubsection{UAV LoS-Path Measurement Densities}
The geometric models for the direction and range/range-rate are given by
\begin{align}
\mm h^{\mathrm a}(\mm x_l)
&=\tfrac{1}{\|\mm p_l\|}[y_l,z_l]^T, \\
\mm h^{\mathrm{rv}}_m(\mm x_l)
&=\bigl[\|\mm p_l\|+\|\mm p_l-\hat{\mm p}_{\mathrm{ue},m}\|,
\;\mm u_{m,l}^T\mm v_l\bigr]^T,
\label{eq:seciv_geometry}
\end{align}
where $\mm p_l=[x_l,y_l,z_l]^T$,
$\mm u_{m,l}=\frac{\mm p_l}{\|\mm p_l\|} + \frac{\mm p_l-\hat{\mm p}_{\mathrm{ue},m}}{\|\mm p_l-\hat{\mm p}_{\mathrm{ue},m}\|}$.

We model the UAV LoS-path measurements as the sum of geometric components and stochastic residuals. To capture the time-varying and non-Gaussian characteristics of these residuals, we employ latent-driven conditional normalizing flow models. Specifically, under the hypothesis that direction candidate $t$ and range/range-rate candidate $j$ of UE $m$ originate from the UAV LoS path, the measurements are modeled as
\begin{align}
    \hat{\boldsymbol\vartheta}_{l,t}
    &=\mm h^{\mathrm a}(\mm x_l)
    +T_{\mathrm a}(\boldsymbol\omega_{0,l}
       +\boldsymbol\xi^{\mathrm a}_{l,t};\mm c_l^{\mathrm a}(\mm x_l)),
    \label{eq:seciv_emission_flow_a}\\
    \hat{\boldsymbol\eta}_{m,l,t,j}
    &=\mm h_m^{\mathrm{rv}}(\mm x_l)
    +T_{\mathrm{rv}}(\boldsymbol\omega_{m,l}
       +\boldsymbol\xi^{\mathrm{rv}}_{m,l,t,j};\mm c_{m,l,t}^{\mathrm{rv}}(\mm x_l)),
    \label{eq:seciv_emission_flow_rv}
\end{align}
where $T_{\mathrm a}$ and $T_{\mathrm{rv}}$ denote invertible conditional flow transformations, 
$\boldsymbol\xi^{\mathrm a}_{l,t}\sim\mathcal N(\mm0,\mm R_{\mathrm a})$, $\boldsymbol\xi^{\mathrm{rv}}_{m,l,t,j}\sim\mathcal N(\mm0,\mm R_{\mathrm{rv}})$, $\mm R_{\mathrm a}$ and $\mm R_{\mathrm{rv}}$ are learnable parameters.
The conditioning inputs are
$\mm c_l^{\mathrm a}(\mm x_l)=\mm p_l$ and $\mm c_{m,l,t}^{\mathrm{rv}}(\mm x_l)=[\mm x_l^T,\hat{\mm p}_{\mathrm{ue},m}^T, \hat{\boldsymbol\vartheta}_{l,t}^T,K_{m,l}]^T$. 
In this formulation, the dynamic latent variables account for temporal variations in the measurement-error distributions, while the conditional flows provide flexible modeling of their non-Gaussian distributions.

Equations \eqref{eq:seciv_emission_flow_a} and \eqref{eq:seciv_emission_flow_rv} can be equivalently expressed as
\begin{align}
    \mm z^{\mathrm a}_{l,t}(\mm x_l)
    &\triangleq T_{\mathrm a}^{-1}\!\left(
    \hat{\boldsymbol\vartheta}_{l,t}
    -\mm h^{\mathrm a}(\mm x_l);
    \mm c_l^{\mathrm a}(\mm x_l)\right)\notag\\
    &=\boldsymbol\omega_{0,l}
      +\boldsymbol\xi^{\mathrm a}_{l,t},
    \label{eq:seciv_inverse_flow_a}\\
    \mm z^{\mathrm{rv}}_{m,l,t,j}(\mm x_l)
    &\triangleq T_{\mathrm{rv}}^{-1}\!\left(
    \hat{\boldsymbol\eta}_{m,l,t,j}
    -\mm h_m^{\mathrm{rv}}(\mm x_l);
    \mm c_{m,l,t}^{\mathrm{rv}}(\mm x_l)\right)\notag\\
    &=\boldsymbol\omega_{m,l}
      +\boldsymbol\xi^{\mathrm{rv}}_{m,l,t,j}.
    \label{eq:seciv_inverse_flow_rv}
\end{align}
Given $\mm x_l$, these equations define linear-Gaussian observation models for the latent variables, with $\mm z^{\mathrm a}_{l,t}$ and $\mm z^{\mathrm{rv}}_{m,l,t,j}$ as equivalent observations. 
The UAV LoS-path measurement densities are then obtained using the change-of-variables rule \cite{papamakarios2021Normalizing}:
\begin{align}
    f^{\mathrm a}_{l,t}(\mm x_l,\boldsymbol\omega_{0,l})
    &\triangleq p(\hat{\boldsymbol\vartheta}_{l,t}
    \mid\mm x_l,\boldsymbol\omega_{0,l})\notag\\
    &=\mathcal N\!\left(
    \mm z^{\mathrm a}_{l,t}(\mm x_l);
    \boldsymbol\omega_{0,l},\mm R_{\mathrm a}\right)
    J^{\mathrm a}(\mm x_l),
    \label{eq:seciv_emission_density_a}\\
    f^{\mathrm{rv}}_{m,l,t,j}(\mm x_l,\boldsymbol\omega_{m,l})
    &\triangleq p(
    \hat{\boldsymbol\eta}_{m,l,t,j}
    \mid\hat{\boldsymbol\vartheta}_{l,t},
    \mm x_l,\boldsymbol\omega_{m,l})\notag\\
    &=\mathcal N\!\left(
    \mm z^{\mathrm{rv}}_{m,l,t,j}(\mm x_l);
    \boldsymbol\omega_{m,l},\mm R_{\mathrm{rv}}\right)
    J^{\mathrm{rv}}(\mm x_l),
    \label{eq:seciv_emission_density_rv}
\end{align}
where
$J^{\mathrm a}(\mm x)=\left|\det\left(\tfrac{\partial\mm z^{\mathrm a}_{l,t}(\mm x)}{\partial\hat{\boldsymbol\vartheta}_{l,t}}\right)\right|$
and
$J^{\mathrm{rv}}(\mm x)=\left|\det\left(\tfrac{\partial\mm z^{\mathrm{rv}}_{m,l,t,j}(\mm x)}{\partial\hat{\boldsymbol\eta}_{m,l,t,j}}\right)\right|$
are the Jacobian determinants.

\subsubsection{Measurement-Set Likelihood}
Under the point-target model, assume the UAV LoS path produces at most one direction measurement per frame and, under that direction, at most one range/range-rate measurement per scheduled UE. All remaining measurements, including UAV NLoS returns and residual static clutter, are modeled as false positives following Poisson point processes \cite{vo2008BayesianFiltering}.
The angular false positives have mean count $\lambda^{\mathrm a}$ and spatial density
$\nu^{\mathrm a}(\boldsymbol\vartheta)$. The range/range-rate false positives have mean count $\lambda^{\mathrm{rv}}$ and spatial density $\nu^{\mathrm{rv}}(\boldsymbol\eta)$.
Let $P_D^{\mathrm a}$ denote the probability
of detecting the UAV LoS direction, and let
$P_{D,m}^{\mathrm{rv}}$ denote the probability
of detecting the range/range-rate measurement for UE $m$,
conditioned on detection of the LoS direction.
For each hypothesized LoS direction, we model the range/range-rate measurement sets as conditionally independent across scheduled UEs given the state $\boldsymbol\chi_l$. Marginalizing over the measurement-association hypotheses, as in \cite{vo2008BayesianFiltering}, yields the measurement-set likelihood
\begingroup
\setlength{\abovedisplayskip}{4pt}
\setlength{\belowdisplayskip}{4pt}
\setlength{\abovedisplayshortskip}{2pt}
\setlength{\belowdisplayshortskip}{4pt}
\begin{equation}
p(\mathcal Z_l|\boldsymbol\chi_l)
=C_l\cdot\left(1-P_D^{\mathrm a}
+\sum_{t=1}^{\widehat K_l}A_{l,t}
\prod_{m\in\mathcal M_l}B_{m,l,t}\right),
\label{eq:seciv_compact_likelihood}
\end{equation}
\endgroup
where
\begingroup
\setlength{\abovedisplayskip}{4pt}
\setlength{\belowdisplayskip}{4pt}
\setlength{\abovedisplayshortskip}{2pt}
\setlength{\belowdisplayshortskip}{4pt}
\begin{equation}
    A_{l,t}\triangleq
    \frac{P_D^{\mathrm a}\,f^{\mathrm a}_{l,t}(\mm x_l,\boldsymbol{\omega}_{0,l})}
    {\lambda^{\mathrm a}\nu^{\mathrm a}(\hat{\boldsymbol\vartheta}_{l,t})},
    \label{eq:seciv_angular_factor}
\end{equation}
\begin{equation}
    B_{m,l,t}\triangleq 1-P_{D,m}^{\mathrm{rv}}
    +\sum_{j=1}^{\widehat J_{m,l,t}}
    \frac{P_{D,m}^{\mathrm{rv}}\,f^{\mathrm{rv}}_{m,l,t,j}(\mm x_l,\boldsymbol{\omega}_{m,l})}
    {\lambda^{\mathrm{rv}}\nu^{\mathrm{rv}}(\hat{\boldsymbol\eta}_{m,l,t,j})}.
    \label{eq:seciv_ue_factor}
\end{equation}
\endgroup
Here, $C_l$ denotes a state-independent likelihood factor, whose expression is omitted for brevity.
To capture state-dependent detection probabilities, we parameterize $P_{D,m}^{\mathrm{rv}}$ and $P_D^{\mathrm a}$ using two MLPs with sigmoid outputs. For each $m\in\mathcal M_l$, the MLP for $P_{D,m}^{\mathrm{rv}}$ takes $\boldsymbol\phi_{m,l}=[\mm h^{\mathrm{rv}}_m(\mm x_l)^T,K_{m,l}]^T$ as input. The MLP for $P_D^{\mathrm a}$ takes $[\mm h^{\mathrm a}(\mm x_l)^T,\tfrac{1}{|\mathcal M_l|}\sum_{m\in\mathcal M_l}\boldsymbol\phi_{m,l}^T]^T$ as input.

\subsubsection{Latent-Marginalized Likelihood}
For importance sampling of the UAV state, we integrate out the latent variables using each particle's predictive density $G_l^{(i)-}$. Combining \eqref{eq:seciv_emission_density_a}-\eqref{eq:seciv_compact_likelihood} and exploiting the factorized Gaussian form of $G_l^{(i)-}$, we obtain the marginal likelihood via Gaussian convolution as
\begingroup
\setlength{\abovedisplayskip}{4pt}
\setlength{\belowdisplayskip}{4pt}
\setlength{\abovedisplayshortskip}{2pt}
\setlength{\belowdisplayshortskip}{4pt}
\begin{align}
\ell_l^{(i)}(\mm x_l)
    &\triangleq\int
    p(\mathcal Z_l|\boldsymbol\chi_l)
    G_l^{(i)-}(\boldsymbol\omega_l)
    \,\mathrm d\boldsymbol\omega_l\notag\\
    &=C_l\cdot\left(1-P_D^{\mathrm a}
    +\sum_{t=1}^{\widehat K_l}\bar A_{l,t}^{(i)}
      \prod_{m\in\mathcal M_l}\bar B_{m,l,t}^{(i)}\right).
    \label{eq:seciv_marginal_likelihood}
\end{align}
\endgroup
Here, $\bar A_{l,t}^{(i)}$ and $\bar B_{m,l,t}^{(i)}$ have the same forms as \eqref{eq:seciv_angular_factor} and \eqref{eq:seciv_ue_factor}, respectively, with $f^{\mathrm a}_{l,t}$ and $f^{\mathrm{rv}}_{m,l,t,j}$ replaced by their latent-marginalized counterparts $\bar f^{\mathrm a,(i)}_{l,t}$ and $\bar f^{\mathrm{rv},(i)}_{m,l,t,j}$, given by
\begingroup
\setlength{\abovedisplayskip}{4pt}
\setlength{\belowdisplayskip}{4pt}
\setlength{\abovedisplayshortskip}{2pt}
\setlength{\belowdisplayshortskip}{4pt}
\begin{align*}
    \bar f^{\mathrm a,(i)}_{l,t}(\mm x)
    &=\mathcal N\!\left(
    \mm z^{\mathrm a}_{l,t}(\mm x);
    \mm m_{0,l}^{(i)-},
    \mm P_{0,l}^{(i)-}+\mm R_{\mathrm a}\right)
    J^{\mathrm a}(\mm x),\\
    \bar f^{\mathrm{rv},(i)}_{m,l,t,j}(\mm x)
    &=\mathcal N\!\left(
    \mm z^{\mathrm{rv}}_{m,l,t,j}(\mm x);
    \mm m_{m,l}^{(i)-},
    \mm P_{m,l}^{(i)-}+\mm R_{\mathrm{rv}}\right)
    J^{\mathrm{rv}}(\mm x).
\end{align*}
\endgroup

\subsection{Measurement Update}
\label{sec:seciv_update}

\subsubsection{Iterative Importance Sampling}
\label{sec:seciv_mis}

We perform importance sampling over $R$ stages, using the weighted particle set from each stage to guide sampling at the next. At the initial stage $r=1$, one particle is drawn from each predictive kernel: $\mm x_{l,1}^{(i)}\sim\kappa_l^{(i)}$, with unnormalized weight $w_{l,1}^{(i)}=W_{l-1}^{(i)}
\ell_l^{(i)}(\mm x_{l,1}^{(i)})$. For $r=2,\ldots,R$, let $\mathcal F_{l,r-1}$
denote the proposal context derived from the
preceding particle set.
For each particle $i$ at stage $r-1$, a new particle is sampled from a proposal distribution,
$\mm x_{l,r}^{(i)}
\sim q(\mm x \mid \mm x_{l,r-1}^{(i)},\mathcal F_{l,r-1})$,
with weight
\begin{equation}
\begin{aligned}
    w_{l,r}^{(i)}
    &=
    \frac{
    W_{l-1}^{(i)}
    \kappa_l^{(i)}(\mm x_{l,r}^{(i)})\ell_l^{(i)}(\mm x_{l,r}^{(i)})
    }{
    q(\mm x_{l,r}^{(i)} \mid \mm x_{l,r-1}^{(i)},\mathcal F_{l,r-1})
    }.
\end{aligned}
\label{eq:seciv_weight}
\end{equation}
The normalized weights are
$\bar w_{l,r}^{(i)}
=w_{l,r}^{(i)}/\sum_j w_{l,r}^{(j)}$. 

\subsubsection{Particle-Interaction Proposal Network}
\label{sec:seciv_proposal_net}

We parameterize the proposal distribution using a particle-interaction network that incorporates
particle-wise likelihood feedback and interactions
across the particle set. 
The network input is the particle feature set
$\mathcal F_{l,r-1}
=\{\mm f_{l,r-1}^{(i)}\}_{i=1}^{N_p}$, where the feature vector $\mm f_{l,r-1}^{(i)}$ of particle $i$ is designed as
\begingroup
\setlength{\abovedisplayskip}{4pt}
\setlength{\belowdisplayskip}{4pt}
\setlength{\abovedisplayshortskip}{2pt}
\setlength{\belowdisplayshortskip}{4pt}
\begin{equation}
\mm f_{l,r-1}^{(i)}
=
\begin{bmatrix}
(\mm x_{l,r-1}^{(i)}- \sum_i\bar w_{l,r-1}^{(i)}
\mm x_{l,r-1}^{(i)})
\oslash\boldsymbol{\zeta}\\
(\mm x_{l,r-1}^{(i)}-\widetilde{\mm x}_l^{(i)})
\oslash\boldsymbol{\zeta}\\
\log(N_p\bar w_{l,r-1}^{(i)})\\
\log\ell_l^{(i)}(\mm x_{l,r-1}^{(i)})
 - \log \max_i\ell_l^{(i)}(\mm x_{l,r-1}^{(i)})\\
\mm e_r
\end{bmatrix}.
\label{eq:seciv_proposal_features}
\end{equation}
\endgroup
Here, $\boldsymbol{\zeta}\in\mathbb R_{>0}^6$ is a learnable scaling vector, and $\mm e_r$ is a one-hot encoding of the stage index $r$.

The particle features are embedded by a shared two-layer MLP,
followed by two Transformer encoder layers that capture interactions
across particles.
For each particle $i$, the resulting embedding
$\smash[t]{\mm t_{l,r}^{(i)}}\in\mathbb R^{64}$
is used to condition a normalizing flow $T_{\mathrm p}$.
Specifically, two MLP heads, each with two layers, generate the base mean
$\smash[t]{\boldsymbol\mu_{l,r}^{(i)}}\in\mathbb R^6$
and the parameters of the lower-triangular Cholesky factor
$\smash[t]{\mm S_{l,r}^{(i)}\in\mathbb R^{6\times6}}$, respectively.
The diagonal entries of $\smash[t]{\mm S_{l,r}^{(i)}}$ are exponentiated
to ensure positivity.
At stage $r$, a new particle is generated as
\begingroup
\addtolength{\belowdisplayskip}{-2pt}
\addtolength{\belowdisplayshortskip}{-2pt}
\begin{equation}
\begin{aligned}
    \mm x_{l,r}^{(i)}
    &=\mm x_{l,r-1}^{(i)}
    +\boldsymbol{\zeta}\odot
    T_{\mathrm p}\big(
    \boldsymbol\mu_{l,r}^{(i)}
    +\mm S_{l,r}^{(i)}\boldsymbol\epsilon_{l,r}^{(i)};
    \mm t_{l,r}^{(i)}
    \big),
\end{aligned}
\label{eq:seciv_proposal_sampling}
\end{equation}
\endgroup
where $\smash[t]{\boldsymbol\epsilon_{l,r}^{(i)}\sim\mathcal N(\mm 0,\mm I_6)}$.
The corresponding proposal density $\smash[t]{q(\mm x|\mm x_{l,r-1}^{(i)},\mathcal F_{l,r-1})}$ can be evaluated using the change-of-variables rule \cite{papamakarios2021Normalizing}. We omit its standard form here for brevity.

After the final proposal stage, the weighted particles $\{(\bar w_{l,R}^{(i)},\mathbf x_{l,R}^{(i)})\}_{i=1}^{N_p}$ represent the UAV-state posterior.

\subsubsection{Latent Update}

\begingroup
\setlength{\abovedisplayskip}{4pt}
\setlength{\belowdisplayskip}{4pt}
\setlength{\abovedisplayshortskip}{2pt}
\setlength{\belowdisplayshortskip}{4pt}
For each UAV-state particle $\mathbf x_{l,R}^{(i)}$ and measurement association hypothesis, the CLG observation equations in \eqref{eq:seciv_inverse_flow_a}-\eqref{eq:seciv_inverse_flow_rv} and the Gaussian predictive density $G_l^{(i)-}$ yield a Gaussian posterior for each latent variable. 
Since the measurement-set likelihood in \eqref{eq:seciv_compact_likelihood} sums over association hypotheses, applying Bayes' rule with $G_l^{(i)-}$ yields a Gaussian-mixture representation of the latent posterior $p(\boldsymbol\omega_l|\mm x_{0:l}^{(i)},\mathcal Z_{1:l})$.
To avoid mixture-component growth across frames, we approximate the marginal posterior of each latent variable by moment matching, as in PDA \cite{bar-shalom2009ProbabilisticData}, and retain the factorized Gaussian form of \eqref{eq:seciv_belief}:
\begin{equation}
\begin{aligned}
&p(\boldsymbol\omega_l\mid\mm x_{0:l}^{(i)},\mathcal Z_{1:l})\approx
\prod_{m=0}^{M}
\mathcal N\left(
\boldsymbol\omega_{m,l};
\mm m_{m,l}^{(i)+},
\mm P_{m,l}^{(i)+}
\right),
\end{aligned}
\label{eq:seciv_latent_projection}
\end{equation}
where the mean and covariance of each Gaussian are given by
\begin{align}
    \mm m_{m,l}^{(i)+}
    &=\sum_{a\in\mathcal A_{m,l}}
      \rho_{m,a}^{(i)}
      \mm m_{m,l,a}^{(i)+},\\
    \mm P_{m,l}^{(i)+}
    &=\sum_{a\in\mathcal A_{m,l}}
      \rho_{m,a}^{(i)}
      \left[
      \mm P_{m,l,a}^{(i)+}
      +\boldsymbol\Delta_{m,l,a}^{(i)}
       \boldsymbol\Delta_{m,l,a}^{(i)T}
      \right].
    \label{eq:seciv_moment_matching}
\end{align}
Here, $a\in\mathcal A_{m,l}$ indexes the association hypothesis for latent variable $\boldsymbol\omega_{m,l}$. For $m=0$, $\mathcal A_{0,l}=\{0,1,\ldots,\widehat K_l\}$, where $a=t$ indicates that direction candidate $t$ originates from the UAV LoS path. For each scheduled UE $m\in\mathcal M_l$, $\mathcal A_{m,l}=\{0\}\cup\{(t,j):1\le t\le\widehat K_l,\ 1\le j\le\widehat J_{m,l,t}\}$, where $a=(t,j)$ indicates that range/range-rate candidate $j$ under direction $t$ originates from the UAV LoS path. In both cases, $a=0$ denotes no associated LoS measurement. For unscheduled UEs, $\mathcal A_{m,l}=\{0\}$. The weight $\rho_{m,a}^{(i)}$ is the marginal posterior probability of association $a$, and $\boldsymbol\Delta_{m,l,a}^{(i)}=\mm m_{m,l,a}^{(i)+}-\mm m_{m,l}^{(i)+}$. For $a\neq0$, $\mm m_{m,l}^{(i)+}$ and $\mm P_{m,l}^{(i)+}$ are obtained by Kalman update,
\begin{align}
    \mm m_{m,l,a}^{(i)+}
    &=\mm m_{m,l}^{(i)-}
      +\mm K_{m,l}^{(i)}
      (\mm z_{m,l,a}^{(i)}
      -\mm m_{m,l}^{(i)-}),\\
    \mm P_{m,l,a}^{(i)+}
    &=(\mm I_2-\mm K_{m,l}^{(i)})
      \mm P_{m,l}^{(i)-},
      \label{eq:seciv_kalman}
\end{align}
where
$\mm K_{m,l}^{(i)}=\mm P_{m,l}^{(i)-}(\mm P_{m,l}^{(i)-}+\mm R_m)^{-1}$, with $\mm R_0=\mm R_{\mathrm a}$ and $\mm R_m=\mm R_{\mathrm{rv}}$ for $m\ge1$. The equivalent observations are $\mm z_{0,l,t}^{(i)}=\mm z_{l,t}^{\mathrm a}(\mm x_{l,R}^{(i)})$, and $\mm z_{m,l,(t,j)}^{(i)}=\mm z_{m,l,t,j}^{\mathrm{rv}}(\mm x_{l,R}^{(i)})$. For $a=0$, the mean and covariance retain their predictions in \eqref{eq:seciv_latent_prediction_mean}-\eqref{eq:seciv_latent_prediction_cov}.

Following the association weighting in PDA, the marginal posterior association probabilities are obtained as
\begin{align}
\rho_{0,t}^{(i)}
&=\frac{C_l\bar A_{l,t}^{(i)}}
{\ell_l^{(i)}(\mm x_{l,R}^{(i)})}
\prod_{m\in\mathcal M_l}\bar B_{m,l,t}^{(i)},\\
\rho_{m,(t,j)}^{(i)}
&=\frac{\rho_{0,t}^{(i)}}{\bar B_{m,l,t}^{(i)}}
\frac{P_{D,m}^{\mathrm{rv}}
\bar f_{m,l,t,j}^{\mathrm{rv},(i)}}
{\lambda^{\mathrm{rv}}
\nu^{\mathrm{rv}}(\hat{\boldsymbol\eta}_{m,l,t,j})}.
\label{eq:seciv_association_weights}
\end{align}
For $a=0$, the corresponding posterior probabilities are $\rho_{0,0}^{(i)}=C_l(1-P_D^{\mathrm a})/\ell_l^{(i)}(\mm x_{l,R}^{(i)})$ and $\rho_{m,0}^{(i)}=1-\sum_{t,j}\rho_{m,(t,j)}^{(i)}$.

Finally, the particles are resampled using their weights, yielding $\{W_l^{(i)},\mm x_l^{(i)}, \{\mm m_{m,l}^{(i)+},\mm P_{m,l}^{(i)+}\}_{m=0}^M\}_{i=1}^{N_p}$.
\endgroup

\subsection{Loss Function Design}
\label{sec:seciv_learning}

\subsubsection{Component Pretraining}

We first pretrain the direction and range/range-rate measurement models separately.
Since ground-truth association labels are unavailable, we generate pseudo-labels using nearest-neighbor association \cite{bar-shalom2009ProbabilisticData}.
Let $\tilde t_l$ and $\tilde j_{m,l}$ denote the pseudo-association indices for LoS direction and range/range-rate measurements, respectively. Let $\mathbf{x}_l^\star=[(\mathbf{p}_l^\star)^T,(\mathbf{v}_l^\star)^T]^T$ denote the ground-truth UAV state.
For each measurement model, we jointly optimize the flow and latent-variable model parameters by minimizing the latent-marginalized predictive negative log-likelihood (NLL).
The per-frame NLL losses are $\mathcal L_l^{\mathrm a}=-\log\bar f^{\mathrm a}_{l,\tilde t_l}(\mathbf x_l^\star)$ and $\mathcal L_l^{\mathrm{rv}}=-\sum\nolimits_m\log\bar f^{\mathrm{rv}}_{m,l,\tilde t_l,\tilde j_{m,l}}(\mathbf x_l^\star)$, where only measurements whose pseudo-labels indicate a detection contribute to the losses.
Then, we pretrain the two detection networks 
at $\mm x_l^\star$ using binary cross-entropy (BCE). Let $d_l^{\mathrm a},d_{m,l}^{\mathrm{rv}}\in\{0,1\}$ denote the binary detection pseudo-labels for the LoS direction and UE~$m$'s range/range-rate, respectively. The per-frame losses 
for the direction and range/range-rate detection networks are $\mathrm{BCE}(P_D^{\mathrm a},d_l^{\mathrm a})$ and $d_l^{\mathrm a}\sum\nolimits_{m\in\mathcal M_l}\mathrm{BCE}(P_{D,m}^{\mathrm{rv}},d_{m,l}^{\mathrm{rv}})$, respectively, where $\mathrm{BCE}(p,d)=-d\log p-(1-d)\log(1-p)$.

With the measurement models frozen, we next pretrain the transition flow $T_{\mathrm x}$ and the proposal by running the tracker recursively on the training sequences.
The transition flow is trained by minimizing the predictive NLL $\mathcal L_l^{\mathrm x}=-\log\sum\nolimits_{i=1}^{N_p}W_{l-1}^{(i)}\kappa_l^{(i)}(\mm x_l^\star)$.
The proposal is trained by minimizing the KL divergence averaged over the proposal stages:
\begingroup
\setlength{\abovedisplayskip}{3pt}
\setlength{\belowdisplayskip}{3pt}
\setlength{\abovedisplayshortskip}{3pt}
\setlength{\belowdisplayshortskip}{3pt}
\begin{equation}
    \mathcal L_l^{\mathrm p}=\frac{1}{R-1}\sum_{r=2}^{R}\sum_{i=1}^{N_p}\frac{W_{l-1}^{(i)} Z_l^{(i)}}{\sum_{j=1}^{N_p} W_{l-1}^{(j)} Z_l^{(j)}}D_{\mathrm{KL}}\bigl(\pi_l^{(i)} \,\|\, q_{l,r}^{(i)}\bigr),
\end{equation}
\endgroup
where $\pi_l^{(i)}(\mm x)=\kappa_l^{(i)}(\mm x)\ell_l^{(i)}(\mm x)/Z_l^{(i)}$ is the posterior density, $Z_l^{(i)}=\int \kappa_l^{(i)}(\mathbf x)\ell_l^{(i)}(\mathbf x)\,\mathrm d\mathbf x$ is the normalizing factor, and $q_{l,r}^{(i)}(\mm x)=q(\mm x|\mm x_{l,r-1}^{(i)},\mathcal F_{l,r-1})$.
The gradient of the KL term in $\mathcal L_l^{\mathrm p}$ is approximated using importance sampling \cite{gu2015NeuralAdaptive}.

\subsubsection{Joint Training}
We train the tracker jointly with loss
\begingroup
\setlength{\abovedisplayskip}{3pt}
\setlength{\belowdisplayskip}{3pt}
\setlength{\abovedisplayshortskip}{3pt}
\setlength{\belowdisplayshortskip}{3pt}
\begin{equation}
\mathcal L_l^{\mathrm{joint}}
=w_1\mathcal L_l^{\mathrm{g}}
+w_2\|\widehat{\mm p}_l-\mm p_l^\star\|_2^2
+w_3\|\widehat{\mm v}_l-\mm v_l^\star\|_2^2,
\end{equation}
\endgroup
where $\mathcal L_l^{\mathrm{g}}=-\log\mathcal N(\mm x_l^\star;\widehat{\mm x}_l,\widehat{\mm P}_l)$, $\widehat{\mm x}_l=\sum_{i=1}^{N_p}W_l^{(i)}\mm x_l^{(i)}$, and $\widehat{\mm P}_l=\sum_{i=1}^{N_p}W_l^{(i)}(\mm x_l^{(i)}-\widehat{\mm x}_l)(\mm x_l^{(i)}-\widehat{\mm x}_l)^T$.
The coefficients $w_1$, $w_2$, and $w_3$ balance the three loss terms.

\section{UE Selection and Subcarrier Allocation}
\label{sec:V}

This section develops a DRL policy to address the cooperative UE selection and subcarrier allocation problem.

\subsection{Problem Formulation}
Before frame $l$, the BS determines the UE selection and subcarrier allocation based on the available information $\mathcal{I}_l$, including the tracker's predictive belief for frame $l$ and reported UE positions.
Each scheduled UE is assigned one contiguous block of subcarriers.
Accordingly, we represent an allocation by an ordered sequence $A_{l}=\smash{\bigl((m_j,K_{m_j,l})\bigr)_{j=1}^{N_{l}}}$, where $N_{l}$ is the number of scheduled UEs, $m_1,\ldots,m_{N_{l}}\in\mathcal{M}$ are distinct UE indices, and UE $m_j$ occupies the $j$-th block, with the blocks arranged in ascending subcarrier order.
Let $K_{\min}$ be the minimum number of subcarriers per scheduled UE and $N_{\max}=\min\{M,\lfloor K/K_{\min}\rfloor\}$.
The feasible set $\mathcal{A}$ comprises all allocations satisfying $N_{l}\in\{1,\ldots,N_{\max}\}$, $K_{m_j,l}\in\{K_{\min},\ldots,K\}$, and $\sum_{j=1}^{N_{l}}K_{m_j,l}=K$.

\begin{figure}[t]
	\centering
    \setlength{\abovecaptionskip}{-5pt}
	\includegraphics[width=0.5\textwidth]{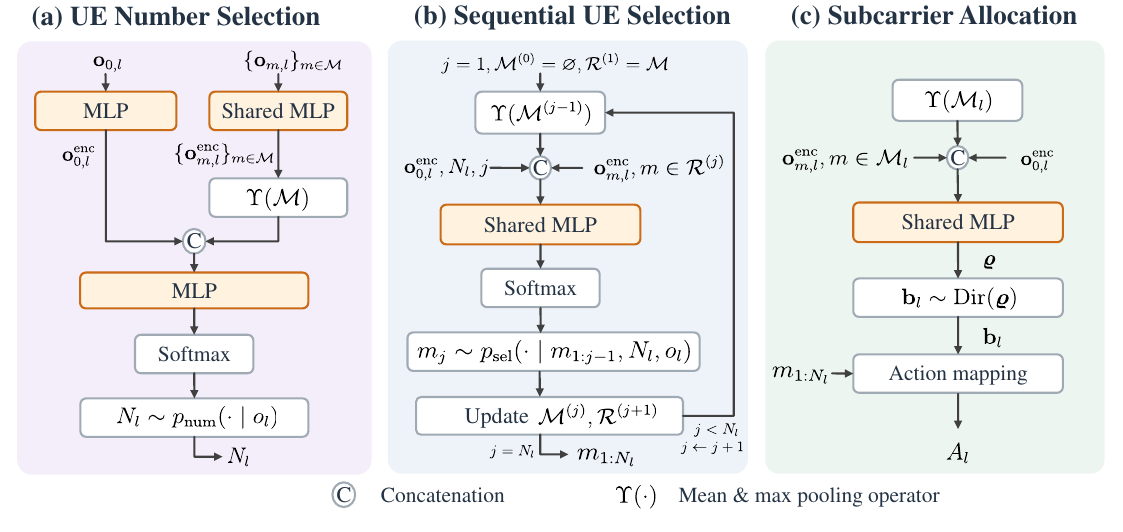}
	\caption{DRL-based UE selection and subcarrier allocation framework.}
	\label{fig:drl}
    \vspace{-10pt}
\end{figure}

Given the tracker's posterior mean estimate $\widehat{\mm x}_l=[\hat{\mm p}_l^T,\hat{\mm v}_l^T]^T$, we define the per-frame tracking cost as
\begingroup
\setlength{\abovedisplayskip}{4pt}
\setlength{\belowdisplayskip}{4pt}
\setlength{\abovedisplayshortskip}{2pt}
\setlength{\belowdisplayshortskip}{4pt}
\begin{equation}
	c_{l}=w_4 \|\hat{\mm p}_{l}-\mm p_{l}^\star\|_2^2
	+w_5 \|\hat{\mm v}_{l}-\mm v_{l}^\star\|_2^2,
	\label{eq:secv_cost}
\end{equation}
\endgroup
where $w_4, w_5 > 0$ are fixed weights. 
Let $\pi$ be an allocation policy over $\mathcal A$, with $A_{l}\sim\pi(\cdot\mid\mathcal I_l)$. 
We aim to minimize the expected average tracking cost, 
i.e., $\min_{\pi}\mathbb{E}_{\pi}[\frac{1}{L}\sum_{l=1}^{L}c_l]$.

\subsection{DRL-based Resource Allocation}
\subsubsection{Observation}
Based on $\mathcal I_l$, we construct the observation $o_l=(\mathbf{o}_{0,l},\{\mathbf{o}_{m,l}\}_{m=1}^M)$, where the global feature vector $\mathbf{o}_{0,l}$ and UE-specific feature vector $\smash{\mathbf{o}_{m,l}}$ are given by
\begingroup
\setlength{\abovedisplayskip}{4pt}
\setlength{\belowdisplayskip}{4pt}
\setlength{\abovedisplayshortskip}{2pt}
\setlength{\belowdisplayshortskip}{2pt}
\begin{align}
\mathbf o_{0,l}
&= \bigl[\, l,\; M,\; \operatorname{vech}(\mathbf\Sigma_{l})^T,\;
   \bar{\mathbf m}_{0,l}^T,\,\operatorname{vech}(\bar{\mathbf P}_{0,l})^T \,\bigr]^T,
   \label{eq:drl_obs_glob}\\
\mathbf o_{m,l}
&= \bigl[\, \mathbf h_m^{\mathrm{rv}}(\bar{\mathbf x}_{l})^T,\;
   \mathbf d_{m,l}^T,\; \bar{\mathbf m}_{m,l}^T,\;
   \operatorname{vech}(\bar{\mathbf P}_{m,l})^T \bigr]^T.
   \label{eq:drl_obs_ue}
\end{align}
\endgroup
Here, $\bar{\mathbf{x}}_{l}=[\bar{\mathbf{p}}_{l}^T,\bar{\mathbf{v}}_{l}^T]^T$ and $\mathbf\Sigma_{l}$ are the predictive mean and covariance used in \eqref{eq:seciv_kernel}, and $\mathbf d_{m,l}=(\hat{\mathbf p}_{\mathrm{ue},m}-\bar{\mathbf p}_{l})/\|\hat{\mathbf p}_{\mathrm{ue},m}-\bar{\mathbf p}_{l}\|$ is the unit vector from the predicted UAV position to the reported position of UE $m$.
For $m=0,\ldots,M$, the marginal predictive mean $\bar{\mathbf m}_{m,l}$ 
and covariance $\bar{\mathbf P}_{m,l}$ of latent $\boldsymbol\omega_{m,l}$ 
are obtained by moment matching the corresponding Gaussian mixture.

\subsubsection{Hierarchical Policy Architecture}
To avoid enumerating the combinatorial action space $\mathcal{A}$, we decompose the action into three sequential parts: choosing the number of scheduled UEs $N_{l}$, selecting an ordered UE sequence $m_{1:N_{l}}=(m_1,\ldots,m_{N_{l}})$, and determining nonnegative unit-sum allocation shares $\mathbf{b}_{l}=(b_{m_j,l})_{j=1}^{N_{l}}$ that are subsequently mapped to integer subcarrier numbers.
With the action represented as $a_{l}=(N_{l},m_{1:N_{l}},\mathbf b_{l})$, we factorize the policy $\pi$ as
\begin{align}
\pi(a_l\mid o_l)
={}&p_{\mathrm{num}}(N_{l}\mid o_l)
 p_{\mathrm{sel}}(m_{1:N_{l}}\mid N_{l},o_l)\notag\\[-2pt]
&\times p_{\mathrm{alloc}}(\mathbf b_{l}\mid m_{1:N_{l}}, \;N_{l},\;o_l).
\label{eq:drl_policy}
\end{align}

As shown in Fig.~\ref{fig:drl}, the policy network uses a set encoder and three MLPs that parameterize the distributions in \eqref{eq:drl_policy}.
An MLP encodes $\mathbf{o}_{0,l}$ into a global embedding $\mathbf{o}_{0,l}^{\mathrm{enc}}$, and a shared MLP encodes each $\mathbf{o}_{m,l}$ into a UE embedding $\mathbf{o}_{m,l}^{\mathrm{enc}}$.
For any UE subset $\mathcal{M}'\subseteq\mathcal{M}$, let $\Upsilon(\mathcal{M}')$ denote the concatenated element-wise mean and maximum of the corresponding UE embeddings, with $\Upsilon(\varnothing)=\mathbf{0}$.
First, an MLP takes $\mathbf{o}_{0,l}^{\mathrm{enc}}$ and $\Upsilon(\mathcal{M})$ as inputs and outputs logits over $\{1,\ldots,N_{\max}\}$. The categorical distribution $p_{\mathrm{num}}$ is obtained by applying softmax to the logits.
Then, UEs are selected autoregressively without replacement, with $p_{\mathrm{sel}}(m_{1:N_l}|N_l,o_l)=\prod_{j=1}^{N_l}p_{\mathrm{sel}}(m_j\mid m_{1:j-1},N_l,o_l)$.
At step $j$, let $\mathcal{M}^{(j-1)}=\{m_1,\ldots,m_{j-1}\}$ and $\mathcal{R}^{(j)}=\mathcal{M}\setminus\mathcal{M}^{(j-1)}$ denote the selected and remaining UE sets, respectively.
For each $m\in\mathcal{R}^{(j)}$, a shared MLP maps $(\mathbf{o}_{m,l}^{\mathrm{enc}},\mathbf{o}_{0,l}^{\mathrm{enc}},\Upsilon(\mathcal{M}^{(j-1)}),j,N_{l})$ to a score $\beta_{j,m}$, yielding
$p_{\mathrm{sel}}(m\mid m_{1:j-1},N_{l},o_l)=\exp(\beta_{j,m})/\sum_{m'\in\mathcal{R}^{(j)}}\exp(\beta_{j,m'})$.
For subcarrier allocation, when $N_{l}=1$, the scheduled UE trivially receives all subcarriers.
For $N_{l}\ge 2$, we parameterize $p_{\mathrm{alloc}}$ by a Dirichlet distribution, i.e., $\mathbf{b}_{l}\sim\operatorname{Dir}(\boldsymbol{\varrho})$, where $\boldsymbol{\varrho}=(\varrho_{m_j})_{j=1}^{N_l}$.
An MLP maps $(\mathbf{o}_{m,l}^{\mathrm{enc}},\mathbf{o}_{0,l}^{\mathrm{enc}},\Upsilon(\mathcal{M}_{l}))$ to the positive concentration parameter $\varrho_{m}$ for each selected UE $m$.

Finally, the policy action $a_{l}$ is converted into a feasible allocation $A_{l}\in\mathcal{A}$.
The scheduled UEs and block order are given directly by $m_{1:N_{l}}$.
To determine $K_{m_j,l}$, each scheduled UE first receives $K_{\min}$ subcarriers. The remaining $K-N_{l}K_{\min}$ subcarriers are then distributed according to $\mathbf b_{l}$ using the standard largest-remainder rounding method.

\subsubsection{Policy Training}
With the tracking module fixed, we train the policy via closed-loop rollouts using proximal policy optimization (PPO) and generalized advantage estimation (GAE) \cite{schulman2017proximal}.
To prevent extreme tracking costs from destabilizing training, we apply a clipped surrogate reward and define $r_l=-c_{l}$ for $c_{l}\le c_0$ and $r_l=-2c_0+c_0^2/c_{l}$ otherwise, where $c_0>0$ is a clipping threshold.
To improve value estimation, we adopt an asymmetric actor--critic design, where the policy observes only $o_l$ while the critic also observes the ground-truth state.
The critic adopts the same set-encoder architecture, followed by an output MLP to estimate state values.
We train the policy by maximizing the clipped PPO objective, and the critic by minimizing the mean-squared error value loss.
During online deployment, actions are sampled from $\pi(a_{l}\mid o_l)$.

\section{Simulation Platform and Model Training}
\label{sec:VI}

This section presents a high-fidelity simulation platform and the training procedures for the proposed deep Bayesian tracker and DRL-based resource allocation policy.

\subsection{Maneuvering UAV Trajectory Generation}
\label{subsec:trajectory_generation}
To investigate the impact of UAV maneuvers on tracking performance, we generate diverse UAV trajectories using a discrete-time Markov jump model. Let $s_l\in\mathcal S\triangleq\{s^{(j)}: j=1,\ldots,J\}$ denote the motion mode in frame $l$, where $J$ is the number of modes. The mode transitions follow
\begin{equation}
    \Pr(s_{l+1}=s^{(j')}| s_l=s^{(j)})
    = [\mm{P}_{\mathrm{mt}}]_{j,j'},
    \label{eq:trajectory_mode_transition}
\end{equation}
where $\mm{P}_{\mathrm{mt}}$ is the mode-transition matrix satisfying $\sum_{j'=1}^{J}[\mm{P}_{\mathrm{mt}}]_{j,j'}=1$. Four modes are considered here: constant velocity (CV), constant acceleration (CA), coordinated turn (CT), and Singer, i.e., $\mathcal S\triangleq\{\mathrm{CV},\mathrm{CA},\mathrm{CT},\mathrm{Singer}\}$.
For each active mode, the UAV motion evolves according to the corresponding standard motion model described in \cite{rongli2003SurveyManeuvering}, with a mode-specific process-noise covariance. The resulting position and velocity define the ground-truth UAV state.

\begin{figure*}[t]
    \centering
    \setlength{\abovecaptionskip}{-3pt}
    \begin{minipage}[t]{0.48\textwidth}
        \centering
        \includegraphics[width=0.97\textwidth]{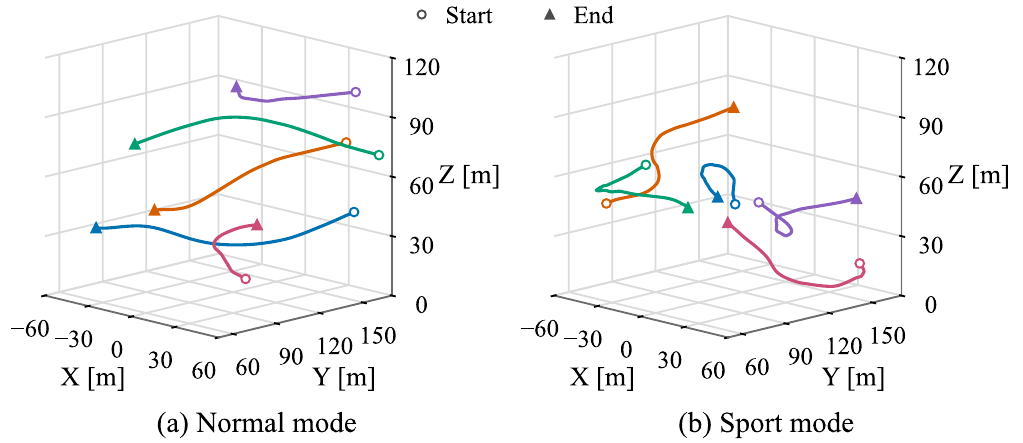}
        \caption{Illustrations of generated trajectories. (a) Normal mode trajectories. (b) Sport mode trajectories.}
        \label{fig:dataset_generation}
    \end{minipage}
    \hfill
    \begin{minipage}[t]{0.48\textwidth}
        \centering
        \includegraphics[width=0.97\textwidth]{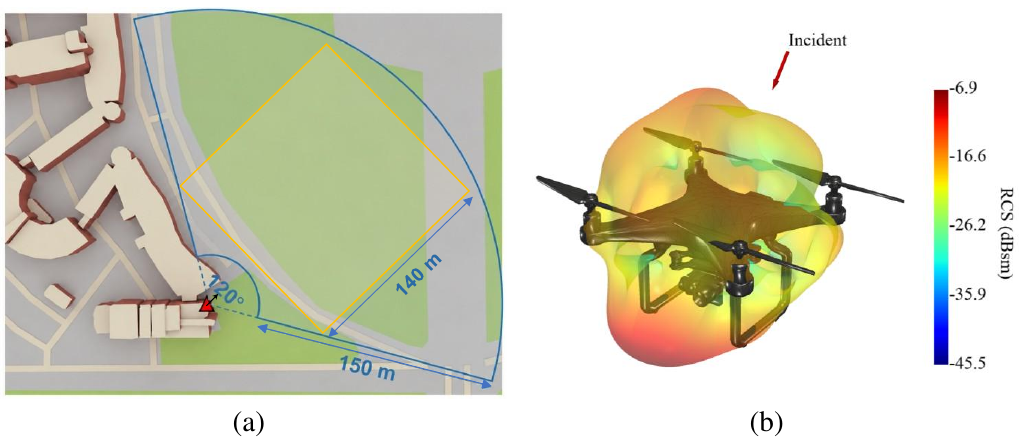}
        \caption{(a) Ray-tracing scenario illustration. (b) Illustration of bistatic UAV RCS pattern obtained from HFSS.}
        \label{fig:rt}
    \end{minipage}
    \vspace{-10pt}
\end{figure*}

We generate two trajectory classes, termed \emph{normal} and \emph{sport}, using the same motion models but different kinematic parameters. The sport class uses more frequent mode transitions, higher kinematic limits, and larger process noise, resulting in more aggressive UAV maneuvers. The corresponding parameters are summarized in Table~\ref{tab:traj_params}. Representative normal and sport trajectories are shown in Figs.~\ref{fig:dataset_generation}(a) and (b). 

\begin{table}[t]
    \centering
    \caption{UAV Trajectory Generation Parameters}
    \label{tab:traj_params}
    \begin{tabular}{llcc}
        \toprule
        \multirow{2.5}{*}{\textbf{Category}}
        & \multirow{2.5}{*}{\textbf{Parameter [Unit]}}
        & \multicolumn{2}{c}{\textbf{Trajectory Class}} \\
        \cmidrule(lr){3-4}
        & & \textbf{Normal} & \textbf{Sport} \\
        \midrule
        \multirow{3}{*}{\shortstack[l]{Kinematic\\limits}}
        & Maximum speed [m/s] & 14.8 & 20.9 \\
        & Maximum acceleration [m/s$^2$] & 5.7 & 10.1 \\
        & Maximum turn rate [$^\circ$/s] & 150.0 & 250.0 \\
        \midrule
        \multirow{4}{*}{\shortstack[l]{Process\\noise}}
        & CV acceleration-noise std. [m/s$^2$] & 0.2 & 1.1 \\
        & CA acceleration-noise std. [m/s$^2$] & 1.1 & 5.6 \\
        & CT turn-rate-noise std. [$^\circ$/s] & 9.0 & 45.0 \\
        & Singer innovation std. [m/s$^2$] & 0.9 & 3.7 \\
        \bottomrule
    \end{tabular}
    \vspace{-5pt}
\end{table}

\subsection{Bistatic RCS and Sensing Channel Simulation} \label{sec:RCS}
The bistatic RCS of the UAV varies with the incident and observation directions. To account for this effect, we use HFSS \cite{HFSS} to simulate a $19\times10\times8$~cm commercial UAV. 
For both incident and observation directions, the azimuth and elevation angles are sampled at $1^\circ$ intervals over $[0^\circ,360^\circ)$ and $[0^\circ,180^\circ)$, respectively. The simulated RCS values are stored in a lookup table indexed by the incident and observation angles. A representative RCS pattern is shown in Fig.~\ref{fig:rt}(b).

We use Sionna RT \cite{sionna} to generate the propagation channels for the real-world campus site shown in Fig.~\ref{fig:rt}(a). The UEs are independently and uniformly distributed within a $120^\circ$ annular sector at a height of $1.5$~m, with horizontal distances of $30$--$180$~m from the BS. Each generated UAV trajectory is randomly placed within a cuboid flight region highlighted in yellow in Fig.~\ref{fig:rt}(a), with a maximum altitude of $120$~m. The static UE--BS propagation paths are ray-traced directly. For the UAV-reflected paths, the UE-to-UAV and UAV-to-BS hops are ray-traced separately and combined to form the cascaded responses, which are then scaled to account for the bistatic RCS, yielding the UAV-reflected channel components $\mm h_{m,l,n,k}^{\text{LoS}} + \mm h_{m,l,n,k}^{\text{NLoS}}$ in (\ref{eq:h}). Finally, the UAV-reflected and static components are combined to form the complete channel.

Each UE uses a per-subcarrier power of $-1.77$~dBm, reaching the maximum transmit power of $P_{\text{max}}=23$~dBm when $300$ subcarriers are allocated. For larger allocation, the per-subcarrier power is uniformly reduced to maintain this limit. The TO and CFO of each UE are modeled as independent Gaussian random walks, with initial standard deviations of $10\,\mathrm{ns}$ and $50\,\mathrm{Hz}$, and one-second increment standard deviations of $4\,\mathrm{ns}$ and $20\,\mathrm{Hz}$, respectively. The system parameters are summarized in Table~\ref{tab:params}.

\begin{table}[t]
    \centering
    \renewcommand{\arraystretch}{1.2}
    \caption{Simulation Parameter Settings}
    \label{tab:params}
    \begin{tabular}{>{\bfseries}c|c|>{\bfseries}c|c|>{\bfseries}c|c}
        \hline
        \textbf{Param.} & \textbf{Value} &
        \textbf{Param.} & \textbf{Value} &
        \textbf{Param.} & \textbf{Value} \\
        \hline
        $N_R^y\times N_R^z$ & $8\times8$ & $f_c$ & $4.9$ GHz & $K$ & $1024$ \\
        $P_{\text{max}}$ & $23$ dBm & $N_s$ & $64$ & $\sigma^2$ & $-100$ dBm \\
        $\Delta f$ & $30$ kHz & $L$ & $50$ & $\Delta t$& $0.2$ s\\
        \hline
    \end{tabular}
    \vspace{-5pt}
\end{table}

\subsection{Data Generation and Model Training}
\label{subsec:training}

Training the tracker requires measurements generated under a resource allocation policy, whereas training the DRL policy relies on a tracker to calculate the rewards. To resolve this interdependence, we adopt a three-stage training procedure. 

Before training, we generate simulation environment data which is reused across the training stages. We consider three UE densities, $M\in\{5,10,15\}$, and two UAV maneuvering classes, \emph{normal} and \emph{sport}. For each configuration, we generate $2000$ independent environment realizations, each comprising a UAV trajectory, the positions of all UEs, and the TO, CFO, and propagation paths of each UE at every frame.

Training proceeds in three stages. First, we generate measurement sets under a heuristic resource-allocation policy to pretrain the tracker. At each frame, the number of scheduled UEs is drawn uniformly from $\{1,\dots,M\}$, the UEs are randomly selected, and the subcarriers are evenly allocated. The corresponding received signals are synthesized from the pre-generated channel data and processed as in Section~\ref{sec:III} to obtain the training measurements. Second, the tracker is fixed, and the DRL policy is trained on episodes collected online by running the closed-loop framework with the stored environment data.
Finally, the tracker is fine-tuned using measurement sets collected under the trained DRL policy. During all stages, the UE positions used by the BS are corrupted by independent zero-mean Gaussian errors with $\sigma_p=3$~m.

In this work, the four flow models in the proposed tracker are implemented using conditional affine RealNVP \cite{dinh2017Density}, each with three coupling blocks. Their conditioning networks are three-layer MLPs of width $32$ with SiLU activations. Tracker training uses $50$-frame sequences with gradients truncated between frames. The loss weights are $(w_1,w_2,w_3)=(1,2,1)$. Unless otherwise stated, we use $N_p=500$ particles, and $R=5$ importance-sampling stages. The DRL model uses two-layer MLPs of width $64$. The PPO clip ratio, discount factor, GAE parameter, and reward clip parameter are set to $0.2$, $0.85$, $0.9$, and $50$, respectively. We train the policy over $3,840$ episodes, with tracking-cost weights $(w_4,w_5)=(1,1)$. 

\begin{figure*}[t] 
    \centering
    \setlength{\abovecaptionskip}{-3pt}
    \begin{minipage}[t]{0.49\textwidth}
        \centering
        \includegraphics[width=0.85\textwidth]{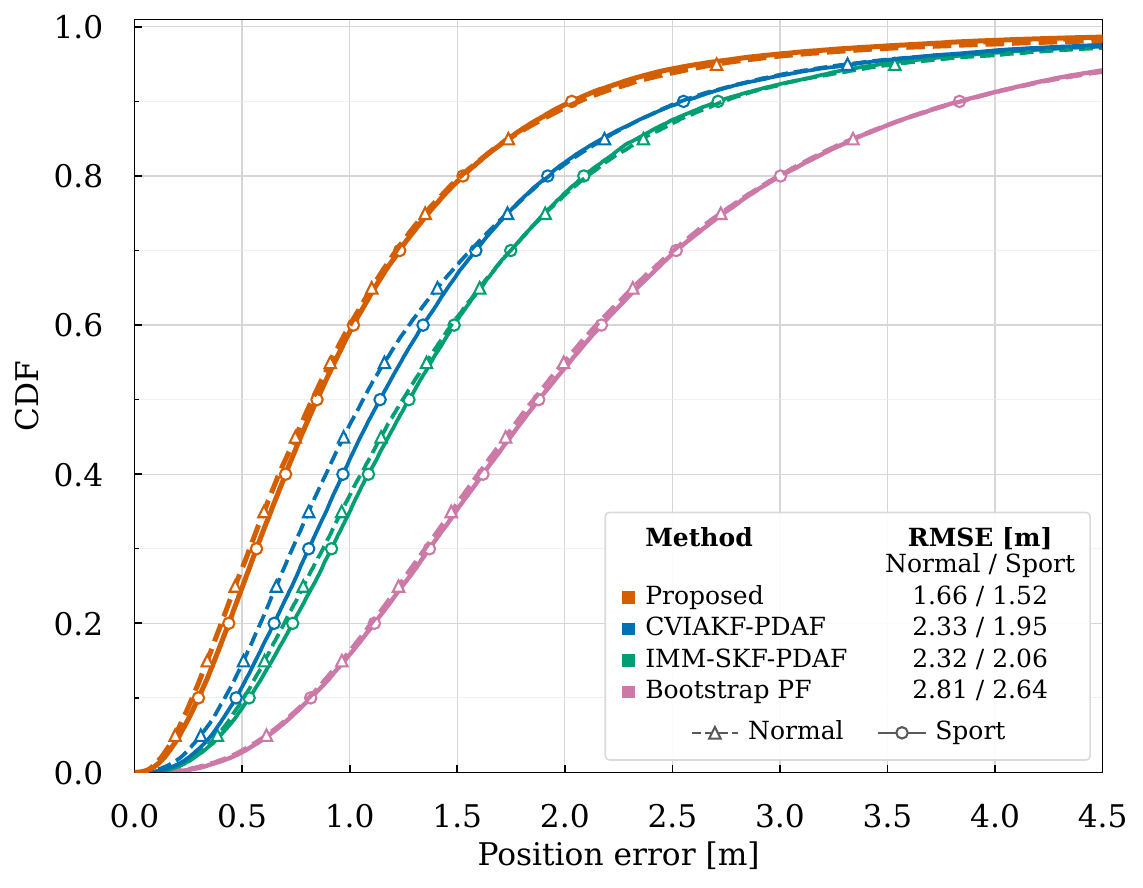}
        \caption{CDFs of the 3D position tracking errors on “Sport mode” and “Normal mode” datasets with noisy UE positions ($\sigma_p = 3$~m).}
        \label{fig:mode_pos}
    \end{minipage}
    \hfill
    \begin{minipage}[t]{0.49\textwidth}
        \centering
        \includegraphics[width=0.85\textwidth]{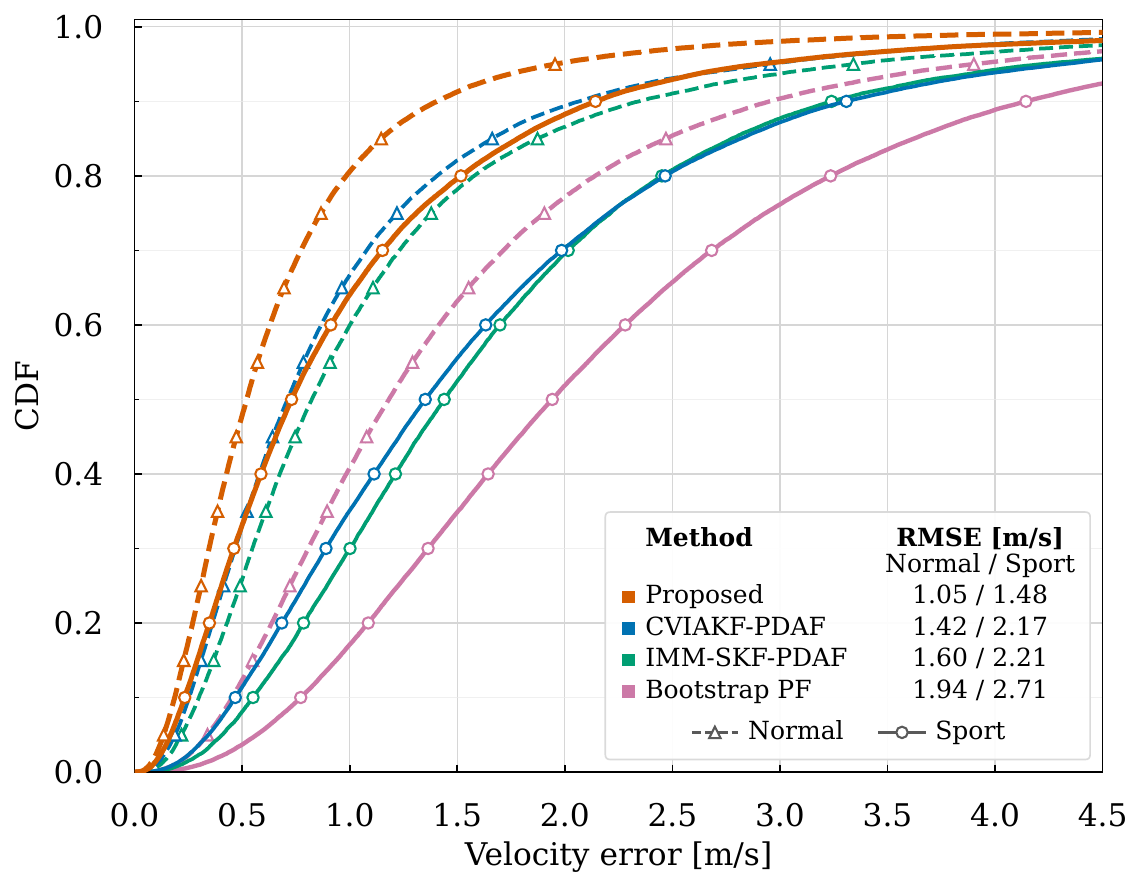}
        \caption{CDFs of the 3D velocity tracking errors on “Sport mode” and “Normal mode” datasets with noisy UE positions ($\sigma_p = 3$~m).}
        \label{fig:mode_vel}
    \end{minipage}
    \label{fig:traj}
\end{figure*}

\begin{figure*}[t]
    \centering
    \setlength{\abovecaptionskip}{-3pt}
    \begin{minipage}[t]{0.49\textwidth}
        \centering
        \includegraphics[width=0.85\textwidth]{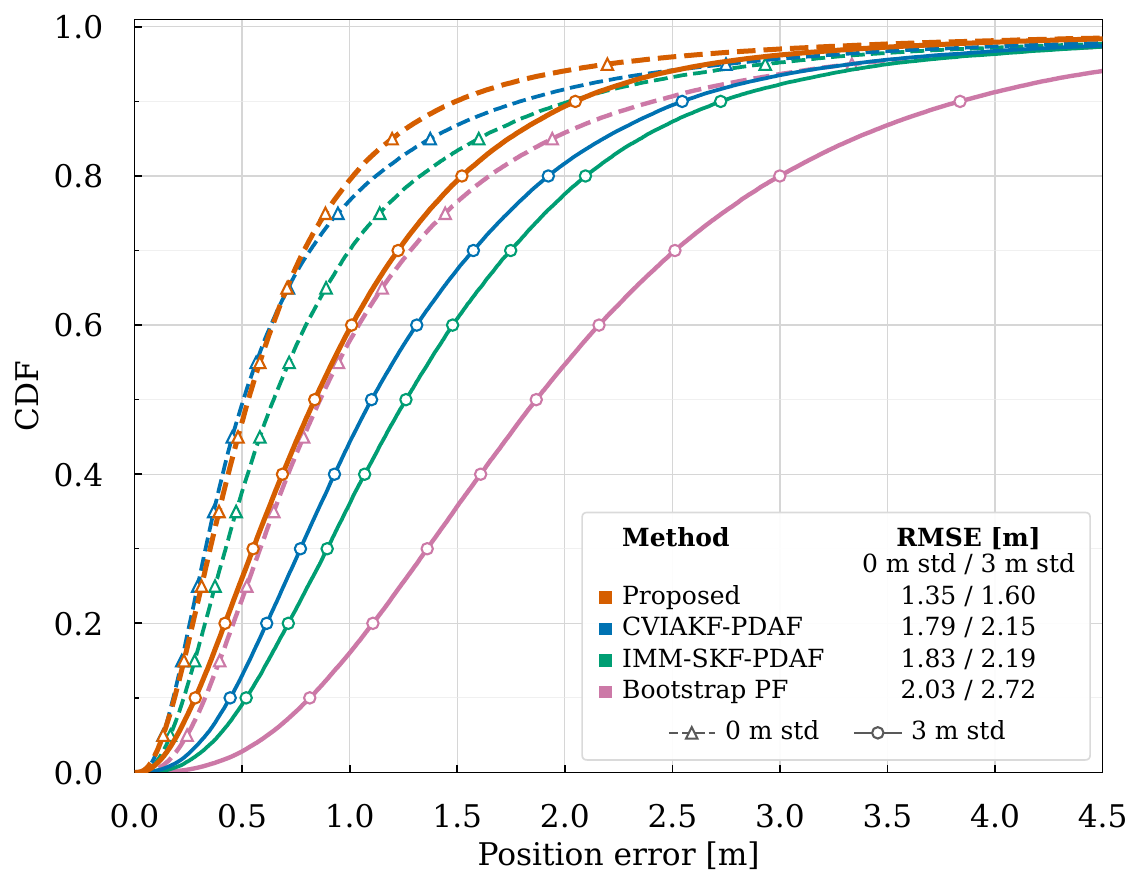}
        \caption{CDFs of the 3D position tracking errors with different UE position error standard deviations ($\sigma_p = \{0, 3\}$~m).}
        \label{fig:bias_pos}
    \end{minipage}
    \hfill
    \begin{minipage}[t]{0.49\textwidth}
        \centering
        \includegraphics[width=0.85\textwidth]{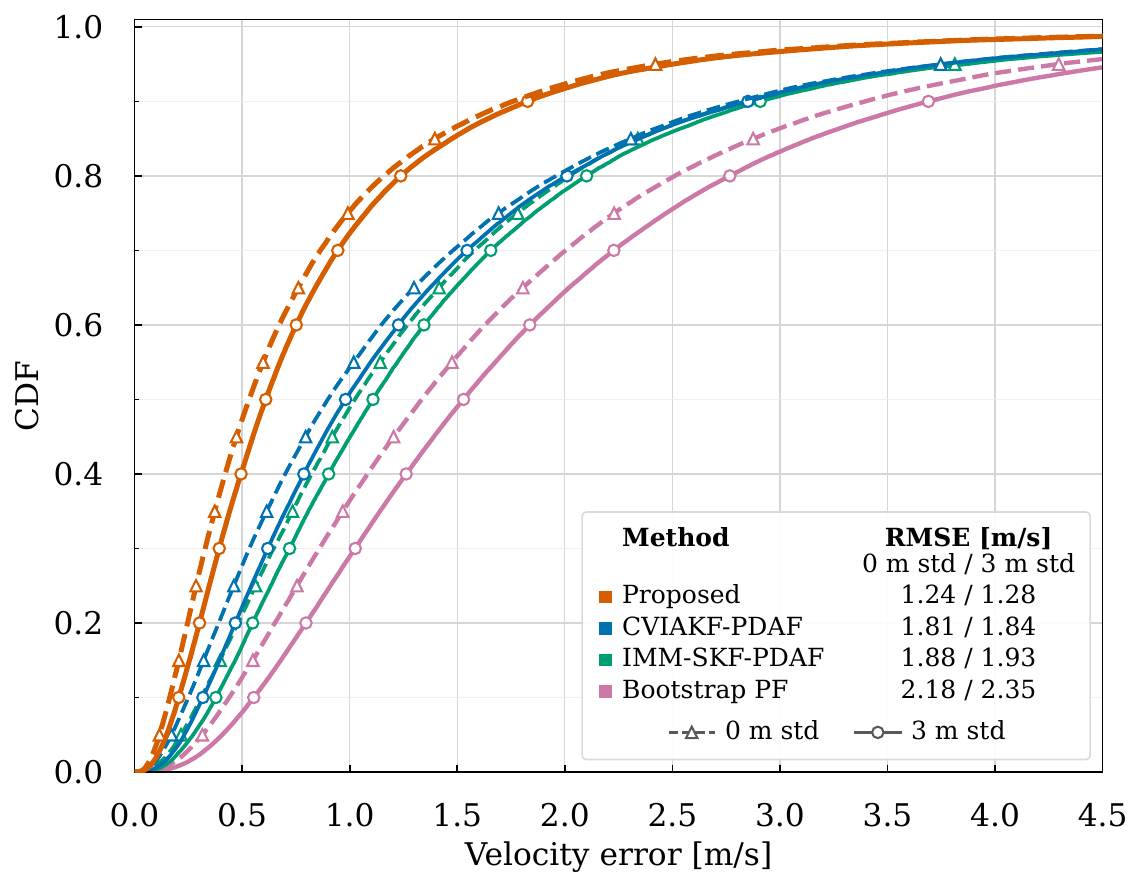}
        \caption{CDFs of the 3D velocity tracking errors with different UE position error standard deviations ($\sigma_p = \{0, 3\}$~m).}
        \label{fig:bias_vel}
    \end{minipage}
    \vspace{-5pt}
\end{figure*}

\section{Simulation Results}
\subsection{Baselines and Metrics}
We consider three baseline trackers for comparison: 
bootstrap PF, Schmidt Kalman filtering with interacting multiple model (IMM) and PDAF (IMM-SKF-PDAF) \cite{bar-shalom2011TrackingData}, and conjugate-computation variational inference adaptive Kalman filter \cite{lan2025JointState} extended with PDAF (CVIAKF-PDAF). 
Bootstrap PF uses CV transition distribution as particle proposal and updates particle weights using Gaussian measurement likelihoods, with association hypotheses marginalized. It serves as a conventional particle-based reference.
IMM-SKF-PDAF tracks maneuvering UAVs with an IMM model bank comprising the same four motion models used for trajectory generation in Section~\ref{subsec:trajectory_generation}, handles ambiguous measurement associations with PDA, and accounts for UE position uncertainty with Schmidt filtering.
CVIAKF iteratively estimates the UAV state, a motion covariance, and a measurement-error covariance to achieve adaptive tracking. Our extension with PDAF here further accounts for the association ambiguity.
The baseline parameters are tuned via grid search on the training dataset.

Tracking accuracy is evaluated using the root mean square error (RMSE) for position and velocity over all frames and test-set trajectories.
To assess particle weight degeneracy, we also report the effective sample size (ESS), defined as $1 / [\sum_{i=1}^{N_p} (\bar w_{l,R}^{(i)})^2]$.

\vspace{-5pt}

\subsection{Performance under different UAV Maneuvers}

Fig.~\ref{fig:mode_pos} and Fig.~\ref{fig:mode_vel} illustrate the cumulative distribution functions (CDFs) of the 3D position and velocity tracking errors, respectively, for the considered schemes under different UAV maneuvering modes. It is observed that the proposed tracker uniformly outperforms all baselines across the entire CDF range. 
In particular, it achieves an overall position RMSE of $1.60$~m and a velocity RMSE of $1.28$~m/s, outperforming the best baseline, CVIAKF-PDAF, by $0.55$~m and $0.56$~m/s, respectively. Notably, under sport-mode trajectories, the velocity accuracy of all baselines deteriorates substantially, whereas the proposed tracker still achieves a velocity RMSE of $1.48$~m/s in sport mode, indicating robustness to UAV maneuvers. The position estimation accuracy is higher under sport mode for all trackers. This may be because the sport-mode UAV can introduce more diverse BS--UE geometries.

\begin{figure*}[t]
    \centering
    \setlength{\abovecaptionskip}{-1pt}
    \begin{minipage}[t]{0.49\textwidth}
        \centering
        \includegraphics[width=0.98\textwidth]{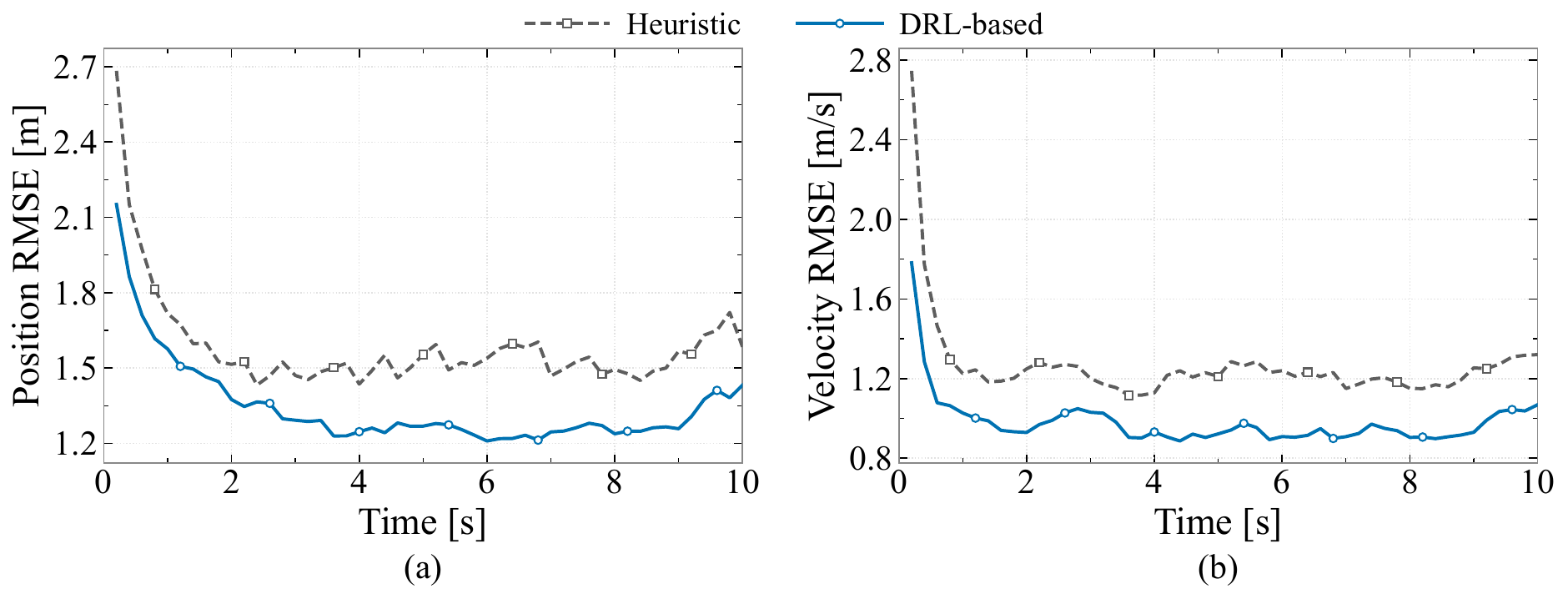}
        \caption{Position RMSE (a) and velocity RMSE (b) of different UE selection and subcarrier allocation policies.}
        \label{fig:drl_comp}
    \end{minipage}
    \hfill
    \begin{minipage}[t]{0.49\textwidth}
        \centering
        \includegraphics[width=0.98\textwidth]{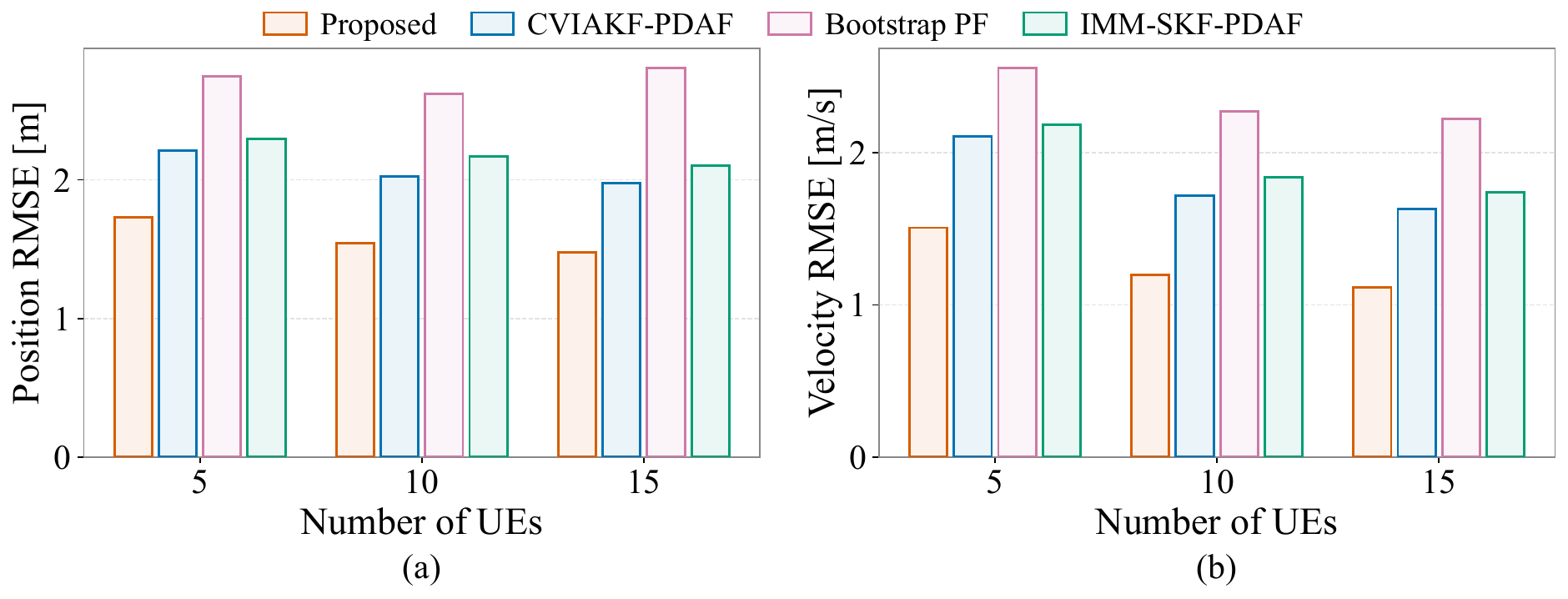}
        \caption{Position RMSE (a) and velocity RMSE (b) under different UE densities.}
        \label{fig:ue_density}
    \end{minipage}
    \vspace{-10pt}
\end{figure*}

\begin{figure}[t]
    \centering
    \setlength{\abovecaptionskip}{-3pt}
    \includegraphics[width=0.45\textwidth]{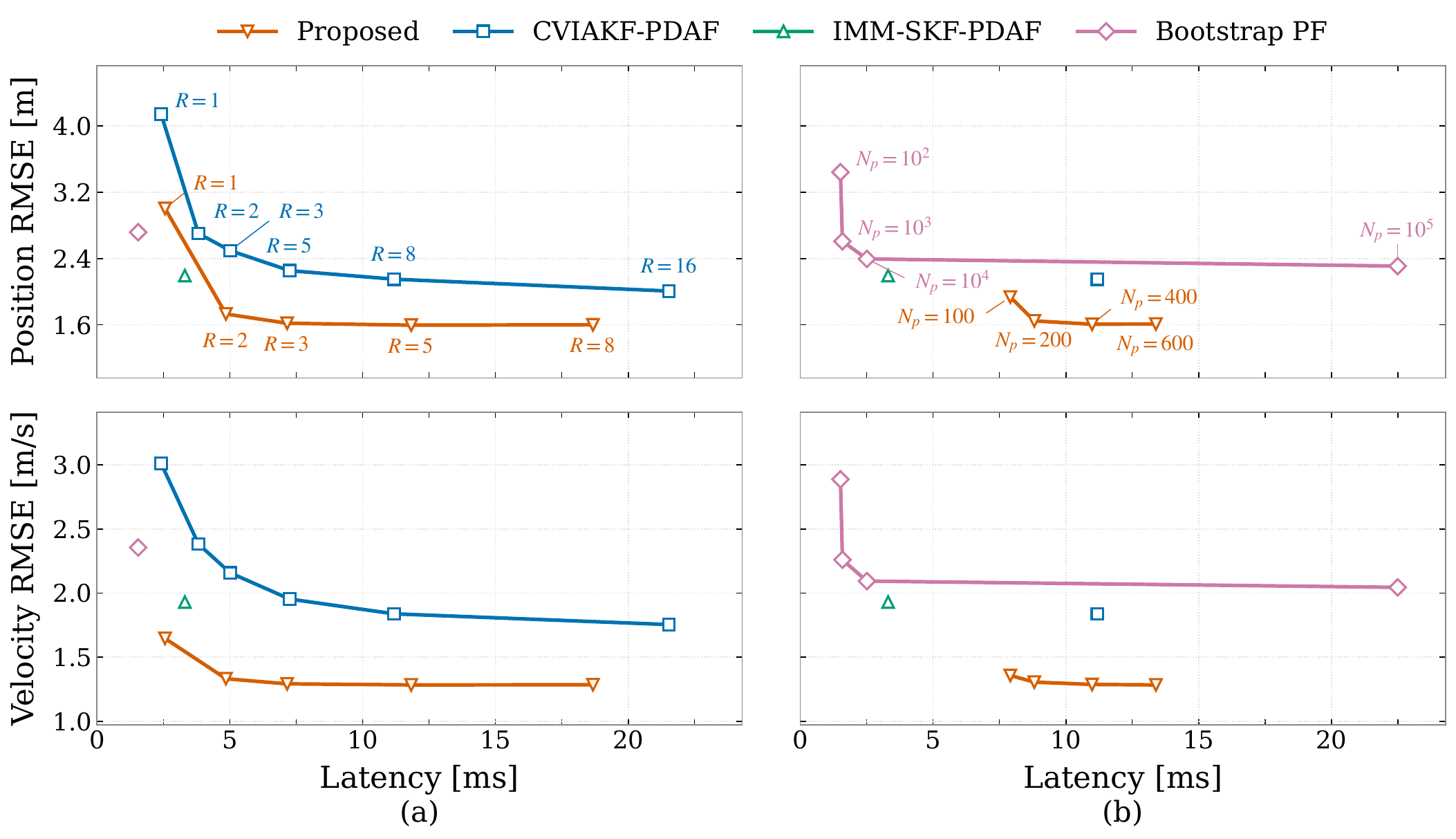}
    \caption{Position and velocity RMSEs versus per-frame
GPU latency (batch size 1).
(a) Effect of iteration count on the proposed tracker
($N_p=500$) and CVIAKF-PDAF.
(b) Effect of particle count on the proposed tracker
($R=5$) and bootstrap PF.}
    \label{fig:accuracy_latency}
    \vspace{-10pt}
\end{figure}

\vspace{-5pt}
\subsection{Robustness to UE Position Errors}
Figs.~\ref{fig:bias_pos} and \ref{fig:bias_vel} show the tracking error CDFs under different levels of UE position uncertainty.
Across all trackers, position estimation is more sensitive to UE position errors than velocity estimation.
The proposed tracker achieves the lowest RMSEs under both conditions.
Increasing the UE position error standard deviation from $0$ to $3$~m increases the position and velocity RMSEs of the proposed tracker by $0.25$~m and $0.04$~m/s, respectively.
At a standard deviation of $3$~m, it outperforms the best-performing baseline, CVIAKF-PDAF, by $25\%$ and $30\%$ in position and velocity RMSE, respectively.

\vspace{-5pt}
\subsection{Performance Under Different Resource Allocation Policies}
Fig.~\ref{fig:drl_comp} compares the position and velocity RMSEs of the proposed tracker over time under the DRL-based policy and the heuristic scheme described in Section~\ref{subsec:training}.
Although the RMSEs decrease rapidly during the initial tracking phase under both policies, the DRL-based policy consistently achieves lower position and velocity RMSEs throughout the tracking period.
The reductions in position and velocity RMSEs are approximately $0.25$~m and $0.30$~m/s, respectively.

\vspace{-5pt}
\subsection{Impact of UE Density}
Fig.~\ref{fig:ue_density} shows the tracking performance at different UE densities under the heuristic resource allocation scheme with $\sigma_p=3$~m.
Across the evaluated trackers, the tracking accuracy generally improves with increasing UE density.
At higher UE densities, the scheme schedules more UEs on average, which may provide the trackers more diverse bistatic sensing geometries.
The proposed tracker achieves the lowest position and velocity RMSEs at all three densities.
Its position and velocity RMSEs decrease by approximately $0.24$~m and $0.39$~m/s, respectively, as $M$ increases from $5$ to $15$.

\begin{table}[t]
  \centering
  \caption{Ablation studies of the proposed tracker under UE-position errors
    of $\sigma_p = 3$ m.}
    \vspace{-5pt}
  \label{tab:amortized-rbpf-ablation}
  \begingroup
  \setlength{\tabcolsep}{3pt}
  \begin{tabular*}{\columnwidth}{@{\extracolsep{\fill}}lrrr@{}}
    \toprule
    Variant & Pos. RMSE [m] & Vel. RMSE [m/s] & Avg. ESS/$N_p$ \\
    \midrule
    \textbf{Full model}      & 1.60 & 1.28 & 0.59 \\
    Gaussian prediction     & 1.68 & 1.33 & 0.58 \\
    Gaussian likelihood     & 2.14 & 1.35 & 0.65 \\
    No temporal latent state & 1.79 & 1.30 & 0.68 \\
    Bootstrap proposal       & 2.51 & 2.82 & 0.13 \\
    \bottomrule
  \end{tabular*}
  \endgroup
  \vspace{-8pt}
\end{table}

\vspace{-5pt}
\subsection{Accuracy--Latency Trade-off}
\label{sec:accuracy_latency}
Fig.~\ref{fig:accuracy_latency} shows the GPU latency--accuracy tradeoff for the considered trackers.
In Fig.~\ref{fig:accuracy_latency}(a), increasing $R$ from $1$ to $3$ substantially reduces both position and velocity RMSEs of the proposed tracker, while further stages yield only marginal improvements.
At a similar latency of approximately $5$~ms, the proposed tracker with $R=2$ achieves approximately $30\%$ and $38\%$ lower position and velocity RMSEs, respectively, than CVIAKF-PDAF with three iterations.
With over $16$ iterations and a substantially higher latency, CVIAKF-PDAF remains less accurate than the proposed tracker.
Fig.~\ref{fig:accuracy_latency}(b) shows the impact of the particle number.
For the proposed tracker, increasing $N_p$ from $100$ to $200$ improves the tracking accuracy, whereas further increasing yields marginal gains while increasing latency from $9$ to $13$~ms. Notably, the proposed tracker with only $100$ particles achieves lower RMSEs than Bootstrap PF with $10^5$ particles at less than half the latency.

\vspace{-5pt}
\subsection{Ablation Study}
Table~\ref{tab:amortized-rbpf-ablation} compares the full tracker with four ablated variants. Replacing the transition flow with a Gaussian model increases both RMSEs by about $5\%$. Replacing the measurement flow with a Gaussian likelihood and removing
the temporal latent state increase position RMSE by $34\%$ and $12\%$, respectively, highlighting the importance of modeling non-Gaussian measurement errors and capturing their temporal correlations with latent variables. Both variants yield higher average normalized ESS values than the full tracker, illustrating that more uniform particle weights do not necessarily imply more accurate state estimates. Replacing the iterative proposal with a bootstrap proposal increases position and velocity RMSEs by $57\%$ and $120\%$, and reduces the average normalized ESS from $0.59$ to $0.13$, highlighting the effectiveness of the iterative proposal in mitigating weight degeneracy and improving accuracy.

\section{Conclusion}
In this work, we investigated 3D position and velocity tracking of a maneuvering UAV in uplink UE-cooperative ISAC systems. We developed a closed-loop framework that integrates deep Bayesian tracking with sensing resource allocation. To capture complex measurement errors, we introduced a latent-variable measurement model based on conditional normalizing flows, with the latent variables recursively inferred alongside the UAV state. We designed a learned RBPF that incorporates learned UAV dynamics, a measurement-set likelihood accounting for association uncertainty, and an iterative proposal module. The predicted UAV-state information and UE-specific measurement-error beliefs then guide a DRL policy for joint UE selection and subcarrier allocation. 
Extensive simulations demonstrate superior tracking performance under challenging practical conditions. 
Future work will explore multi-UAV tracking and experimental validation.

\bibliographystyle{IEEEtran}
\bibliography{reference}

\end{document}